# InRaST: Accelerating Gaussian-Splatting SLAM with In-Rasteriser Second-Order Tracking

Haichuan Li
haichuan.li@evenrobot.com
https://haichuan.evenrobot.com/blog/inrast/

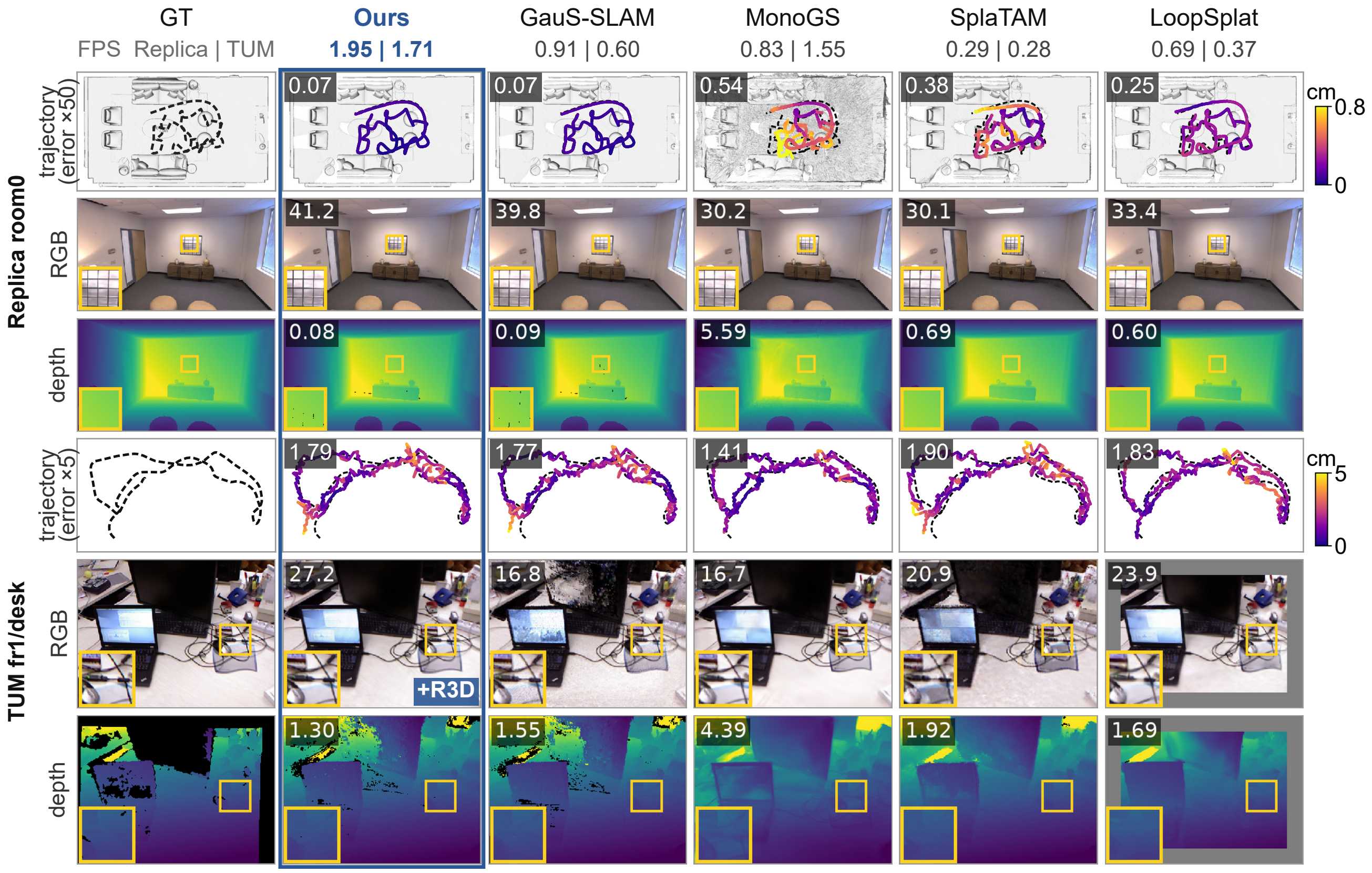

Figure 1. **InRaST makes rendering-based Gaussian-splatting SLAM up to 4.3$\times$ faster while keeping the trajectory and map quality of its host.** Headers: SLAM FPS on Replica-8 and TUM-3 (Table 1). Trajectory rows: estimated path (coloured by per-frame position error) against ground truth (dashed) on Replica room0 and TUM fr1/desk, with the deviation magnified 50$\times$ and 5$\times$; badges give the ATE (cm). Image rows: rendered RGB and depth with PSNR (dB) and depth L1 (cm); insets magnify the yellow boxes.

## Abstract

*Rendering-based Gaussian-splatting SLAM tracks the camera by minimising a photometric and depth rendering loss with a first-order optimiser, which costs tens of forward and backward passes through the rasteriser for every frame. We present InRaST (In-Rasteriser Second-order Tracking), a tracking and scheduling framework that replaces this optimiser with a Levenberg–Marquardt solver that runs inside the rasteriser. A dedicated kernel re-traverses the per-tile primitive lists of the forward pass, forms each pixel's pose Jacobian in registers and reduces the weighted products directly to the normal equations of the pose. The full Jacobian is therefore never stored and no backward pass is needed, and a coarse-to-fine image pyramid lets a few such steps converge from a constant-velocity prediction. The formulation covers both common primitive types: exact forward-mode derivatives of the alpha-blended ray–surfel*

*intersection for 2D surfels, and a joint pose-and-exposure solve for 3D Gaussians. A non-blocking schedule and a synchronisation-free map step remove the remaining waits between tracking and mapping, while the host's map representation and mapping algorithm stay unchanged. We build two complete SLAM systems on this framework, a surfel system on the GauS-SLAM back-end and a 3D-Gaussian system on the MonoGS back-end. Against the systems they build on, they run 1.8–4.3× faster end to end on Replica and TUM RGB-D ($-45$ to $-77\,\%$ time per frame), with lower trajectory error on Replica and at most 11.5 % higher error on TUM RGB-D. Among the rendering-based systems, InRaST is the most accurate on Replica and the InRaST-3DGS the fastest on both datasets.*

## 1. Introduction

Dense RGB-D SLAM with a Gaussian-splatting map [22] builds a scene model that can be rendered and differentiated with respect to the camera. *Rendering-based* systems track the camera by minimising a photometric and depth error between the rendered map and the input frame with first-order updates [21, 29, 43], on 3D Gaussians or on 2D surfels [16, 39, 47]. Each update costs a render and a backward pass; GauS-SLAM [39] runs 40–120 Adam iterations per frame, and both it and MonoGS [29] stay below two frames per second (Table 1). We replace this tracker with a second-order one and keep the host's mapping and back-end. Robust coarse-to-fine Gauss–Newton alignment is classical in dense RGB-D odometry [3, 23, 24, 32]; following VIGS-Fusion [31], we reduce the normal equations inside the rasteriser. Prior surfel trackers use first-order updates [4, 7, 30, 39, 44, 47] or ICP on rendered geometry [5]. For surfels, each thread walks its pixel's list with the forward-pass rules and carries forward-mode tangents of the analytic ray–surfel pose Jacobian [4, 30, 47] through transmittance, depth moments and running median; for 3D Gaussians, we use a centre-only Jacobian and estimate the affine exposure of the MonoGS back-end jointly with pose.

A faster tracker alone does not give a faster system: in GauS-SLAM the frontend waits for its back-end longer than it tracks. We make the schedule non-blocking and remove host synchronisations from the map step, following established practice [25, 27], without changing the host's results.

On the test sets, both systems run 1.8–4.3× faster than the system they build on (Table 2). InRaST-3DGS is 3.9× faster than MonoGS on TUM RGB-D at equal error and faster and more accurate on Replica; InRaST is 2.1–2.9× faster than GauS-SLAM, more accurate on Replica and 0.15 cm behind on TUM RGB-D. InRaST is faster than every rendering-based baseline on both datasets and the most accurate on Replica; an optional appearance layer on its surfel geometry gives the highest TUM PSNR. Contributions:

- A second-order tracker for Gaussian-splatting SLAM that solves damped Levenberg–Marquardt steps on a coarse-to-fine image pyramid, with the pose normal equations accumulated inside the rasteriser. We derive it for two primitive types: for 2D surfels, an exact per-pixel Jacobian of the alpha-blended ray–surfel intersection, including the surface-aware depth, obtained by forward-mode tangents; for 3D Gaussians, a joint pose-and-exposure solve with a centre-only analytic Jacobian.
- A per-frame time breakdown of the host system and a non-blocking schedule with a synchronisation-free map step that removes its waits without changing its results.
- Two complete SLAM systems built on this framework, on the GauS-SLAM and MonoGS back-ends, that run 1.8–4.3× faster end to end than the systems they build on, and an optional post-SLAM stage that refines a 3D-Gaussian appearance layer on the fixed surfel geometry.
- An evaluation in which every baseline runs in its released design and all systems are scored by one evaluator, under a pre-registered development, held-out and test protocol.

## 2. Related work

**Gaussian-splatting and surfel RGB-D SLAM.** SplaTAM [21], MonoGS [29], GS-SLAM [43], Gaussian-SLAM [45] and LoopSplat [49] track by first-order optimisation of a rendering loss on 3D Gaussian maps; RTG-SLAM [34] and GS-ICP SLAM [10] use ICP-type registration, Photo-SLAM [17] and CaRtGS [6] sparse features. GauS-SLAM [39] tracks with Adam against local 2D-surfel maps [16], renders a surface-aware depth and merges the local maps in a back-end. 2DGS-SLAM [47], $S^3$LAM [4], 4DTAM [30] and triangle-splatting SLAM [7] take gradient steps on analytic pose gradients; Geo2DGS-SLAM [44] adds a rendering-based local refinement; 2D Gaussian Primitive SLAM [5] uses point-to-plane ICP on primary-hit geometry; GAD-SLAM [19] tracks against a 2D Gaussian proxy; see also [1, 2].

**Second-order pose estimation on splatting maps.** Gauss–Newton and Levenberg–Marquardt [28] with robust weights [18] are classical in direct dense alignment [3, 23, 24, 41]. VIGS-Fusion [31] accumulates $6 \times 6$ pose normal equations with Huber weights inside its tile rasteriser on a 3D Gaussian map and solves them by LM with inertial factors; LM with finite-difference Jacobians [36], iterated Kalman updates [13], factor graphs [48] and Gauss–Newton [8, 9] have also been applied to rendering residuals of splatting maps. Second-order optimisation of the map parameters with known poses is studied in [12, 14, 20, 26, 33]; we use second-order steps only for the pose.

**Throughput and appearance.** Asynchronous tracking and mapping goes back to PTAM [25]; kernel-level speedups of the 3DGS backward pass are studied in [27] and batched multi-view training in [46]. MonoGS models per-frame exposure and LoopSplat has an optional exposure model [29, 49].

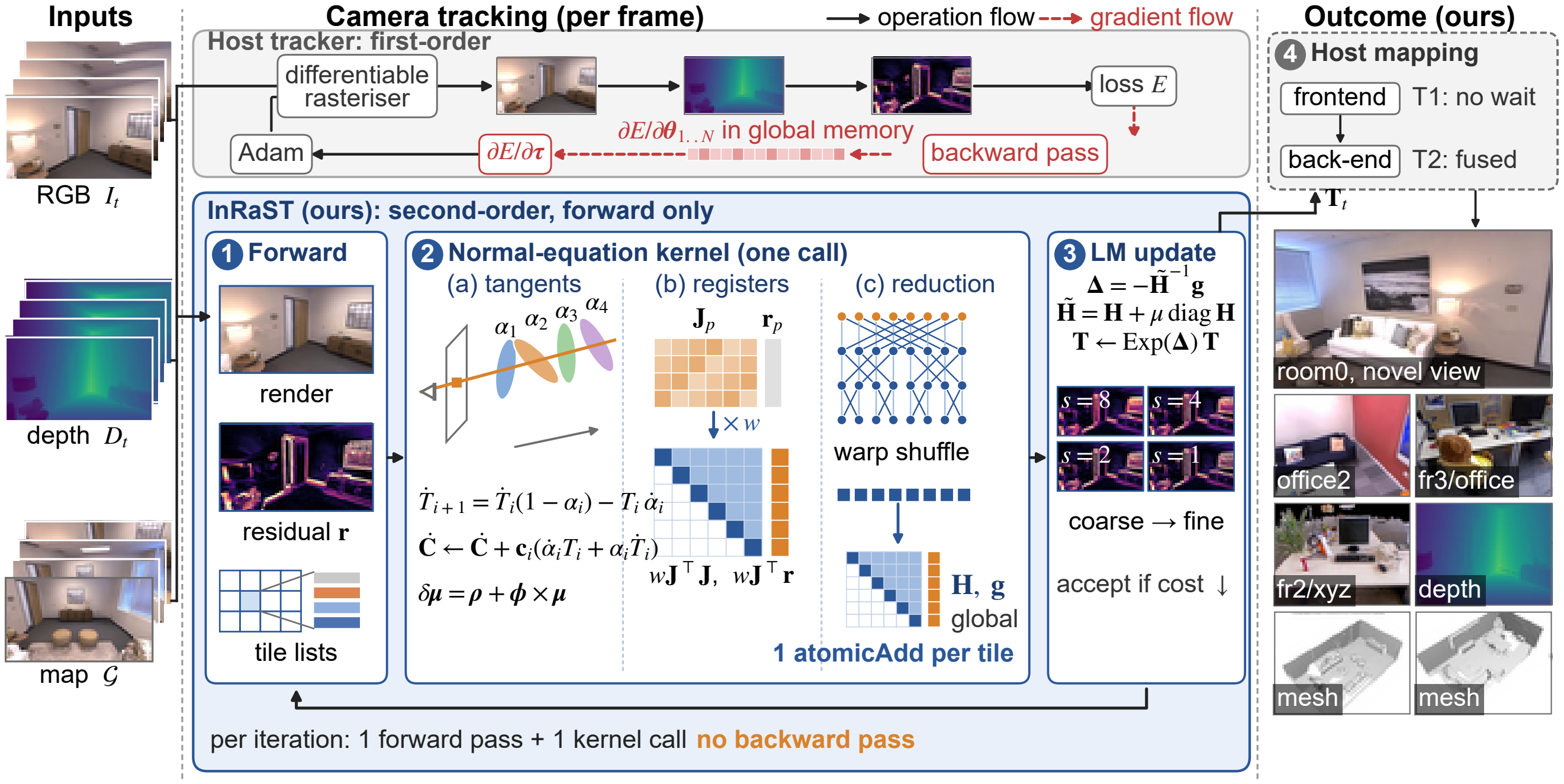

Figure 2. **Overview of InRaST.** *Top:* the host's first-order tracker runs a forward and a backward pass through all primitives in every iteration and writes per-primitive gradients to global memory. *Bottom:* InRaST has a forward data flow only. Each LM iteration costs one forward pass **(1)** and one call of the normal-equation kernel **(2)**, which re-traverses the per-tile lists of the forward pass: (a) each thread carries forward-mode pose tangents of transmittance, colour and depth along its pixel's list; (b) the rows $\mathbf{J}_p$ and the products $w\mathbf{J}_p^\top\mathbf{J}_p$, $w\mathbf{J}_p^\top\mathbf{r}_p$ stay in registers; (c) warp shuffles and one atomic addition per tile reduce them, so only $\mathbf{H}$ and $\mathbf{g}$ (29 floats for surfels) reach global memory. **(3)** Damped steps on the pyramid $s = 8, 4, 2, 1$, accepted if the cost decreases. **(4)** Mapping keeps the host algorithm; the frontend no longer waits for the back-end (T1) and the map step is fused (T2). *Right:* renders, depth and TSDF meshes of InRaST.

# 3. Method

Both instantiations keep the host system's map representation, forward model, keyframing and mapping algorithm and change two parts: the per-frame camera tracker (Secs. 3.1–3.3) and the implementation and schedule of mapping (Sec. 3.4). InRaST builds on the released GauS-SLAM code (MIT licence) [39], InRaST-3DGS on MonoGS [29] (commit `6c9254c`). An optional post-SLAM appearance refinement is described in Sec. 3.5.

## 3.1. Second-order tracking inside the rasteriser

The pose $\mathbf{T} \in SE(3)$ maps world to camera coordinates and is updated as $\mathbf{T} \leftarrow \operatorname{Exp}(\boldsymbol{\tau})\,\mathbf{T}$ with $\boldsymbol{\tau} = (\boldsymbol{\rho}, \boldsymbol{\phi}) \in \mathbb{R}^6$. The tracker minimises a robust colour and depth cost $E(\mathbf{x}) = \sum_{q,k} \rho_{\delta_k}\big(r_k(q; \mathbf{x})\big)$ over the pose and, where the host has them, appearance parameters $\mathbf{x}$, with residuals $r_k$ of channel $k$ (three colours, depth) at pixel $q$. With IRLS weights $w$, the rasteriser accumulates

$$\mathbf{H} = \sum_{q,k} w\,\mathbf{J}^\top\mathbf{J}, \qquad \mathbf{g} = \sum_{q,k} w\,r\,\mathbf{J}^\top \tag{1}$$

in one kernel that re-traverses the per-tile lists of the forward pass and keeps all Jacobian rows in registers (Fig. 2). On pyramid levels $s \in \{8, 4, 2, 1\}$, residuals and rows are area-averaged over $s \times s$ blocks of the full-resolution render; since pooling is linear, this is the exact Jacobian of the pooled residual. The LM step $\boldsymbol{\Delta} = -(\mathbf{H} + \mu \operatorname{diag} \mathbf{H})^{-1}\mathbf{g}$ is accepted if the robust cost under the current weights decreases ($\mu_0 = 10^{-4}$, $\div 3$ on acceptance, $\times 4$ on rejection, at most 8 trials). The solve starts from a constant-velocity prediction, falls back to the previous pose on divergence (Appendix E), and writes its result into the host's tracker state, so mapping and keyframing are unchanged.

## 3.2. Instantiation on 2D surfels (InRaST)

**Forward model.** A surfel $i$ has a centre $\boldsymbol{\mu}_i$, tangent axes $\mathbf{t}_{u,i}, \mathbf{t}_{v,i}$, scales $s_{u,i}, s_{v,i}$, opacity $o_i$ and colour $\mathbf{c}_i$ [16]. The ray of pixel $p$ meets the surfel plane at local coordinates $(u_i, v_i)$ and depth $z_i$; $\alpha_i = \min(0.99,\, o_i\hat{G}_i)$, where $\hat{G}_i$ combines the surfel Gaussian with a screen-space low-pass term. Front to back, $T_{i+1} = T_i(1 - \alpha_i)$, $A = \sum_i \alpha_i T_i$ and $C = \sum_i \mathbf{c}_i \alpha_i T_i$. GauS-SLAM's *surface-aware* depth $D$ weights depth contributions by a function of the running median depth $m$ and the running depth variance [39]; tracking uses $\hat{D} = D/(A + \epsilon)$.

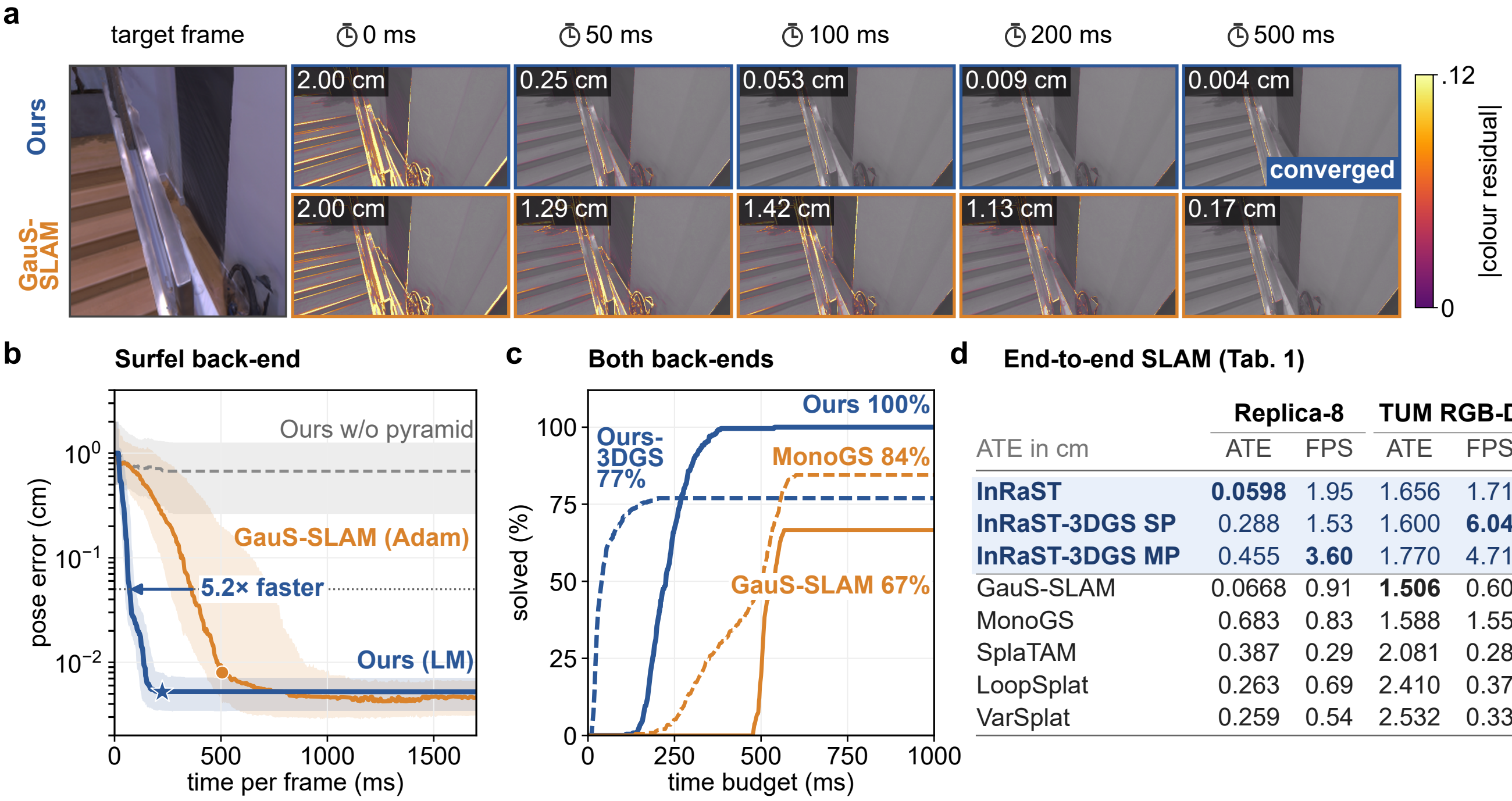

**d** **End-to-end SLAM (Tab. 1)**

| | Replica-8 | | TUM RGB-D | |
| --- | --- | --- | --- | --- |
| ATE in cm | ATE | FPS | ATE | FPS |
| **InRaST** | **0.0598** | 1.95 | 1.656 | 1.71 |
| **InRaST-3DGS SP** | 0.288 | 1.53 | 1.600 | **6.04** |
| **InRaST-3DGS MP** | 0.455 | **3.60** | 1.770 | 4.71 |
| GauS-SLAM | 0.0668 | 0.91 | **1.506** | 0.60 |
| MonoGS | 0.683 | 0.83 | 1.588 | 1.55 |
| SplaTAM | 0.387 | 0.29 | 2.081 | 0.28 |
| LoopSplat | 0.263 | 0.69 | 2.410 | 0.37 |
| VarSplat | 0.259 | 0.54 | 2.532 | 0.33 |

Figure 3. **Per-frame tracking convergence** on fixed ground-truth-pose maps. **(a)** One solve on Replica frl_apartment_0 from a 2 cm / $1^\circ$ start: colour residual on the target frame at equal wall-clock times, with the pose error. InRaST reaches 0.004 cm within 500 ms; GauS-SLAM's Adam tracker is at 0.17 cm. **(b)** Median pose error over time for 240 solves on the four Replica development scenes. InRaST reaches 0.05 cm $5.2\times$ sooner and stops after a median of 224 ms (star); the released 40-iteration Adam tracker stops at 506 ms (dot). **(c)** Fraction of solves within a per-frame time budget; solid: surfel back-end, dashed: 3D-Gaussian back-end (348 problems on Replica and ICL-NUIM). Within 100 ms InRaST-3DGS solves 70 %, MonoGS none. **(d)** End-to-end results on the test set (Table 1).

**Objective, robust scale and colour offset.** The tracker minimises GauS-SLAM's released tracking objective,

$$E(\mathbf{T}) = \sum_{p\in\mathcal{M}} \left( \lambda_D \left|\hat{D}_p(\mathbf{T}) - D_p^o\right| + \lambda_C \sum_c \left|C_{pc}(\mathbf{T}) - I_{pc}\right| \right), \tag{2}$$

with $\lambda_D = 1$, $\lambda_C = 0.5$ and the mask $\mathcal{M} = \{p : D_p^o > 10^{-5}, \hat{D}_p > 10^{-5}, A_p > 0.9\}$, through IRLS weights $w = \lambda / \max(|r|, \delta)$. The scale is estimated at the start of every level from the pooled residuals, $\delta_D = \max(10^{-4}\,\mathrm{m},\ 1.4826\ \mathrm{MAD}(r_D))$, $\delta_C = \max(10^{-3},\ 1.4826\ \mathrm{MAD}(r_C))$, following [18, 24] and trials are accepted on the matching smoothed $L_1$ cost. On every level a common colour offset $b_c = -\operatorname{median}_{p\in\mathcal{M}}(r_{pc})$ is added to the colour residuals; it does not enter the Jacobian. The tracker is therefore a 6-DoF LM with a per-level additive colour offset. Coarse levels use a pooled pixel only if all its $s^2$ pixels lie in $\mathcal{M}$; the level ends when $\|\boldsymbol{\Delta}\| < 10^{-5}s$.

**Per-pixel Jacobian by forward-mode tangents.** Under $\boldsymbol{\tau}$ a surfel's camera-frame centre and axes move by $\delta\boldsymbol{\mu} = \boldsymbol{\rho} + \boldsymbol{\phi} \times \boldsymbol{\mu}$ and $\delta\mathbf{t} = \boldsymbol{\phi} \times \mathbf{t}$, which gives the analytic 2DGS pose Jacobian of $(u_i, v_i, z_i)$ and $\alpha_i$ [4, 30, 47] (Appendix A). Instead of storing per-intersection state, each thread walks its pixel's list front to back with the rules of the released forward pass and carries tangents of the transmittance, depth moments, running median and colour sums (42 scalars for six axes). One pass yields $\partial\hat{D}_p/\partial\boldsymbol{\tau}$ and $\partial C_{pc}/\partial\boldsymbol{\tau}$, including the surface-aware depth, and is the exact Jacobian of the rendering with its discrete compositing decisions held at the current pose (Appendix B).

### 3.3. Instantiation on 3D Gaussians (InRaST-3DGS)

MonoGS renders colour $\hat{C}$, alpha-blended centre depth $\hat{D}$ and opacity $\hat{O}$, and models each frame's appearance as $\tilde{I} = e^a\hat{C} + b$ [29]. Our tracker solves for pose and exposure jointly, $\mathbf{x} = (\boldsymbol{\tau}, a, b)$, with Huber costs on colour and depth, the MonoGS colour/depth balance and masks, and a weak prior tying $(a, b)$ to the previous frame. Its Jacobian is *centre-only*: opacities, compositing weights and depths are differentiated through the projected Gaussian centres with the 2D conic held fixed. The resulting gradient matches finite differences of the full cost (cosine $\geq 0.975$ on development frames), and one kernel call returns the $8\times8$ system (39 values). Details are in Appendix C.

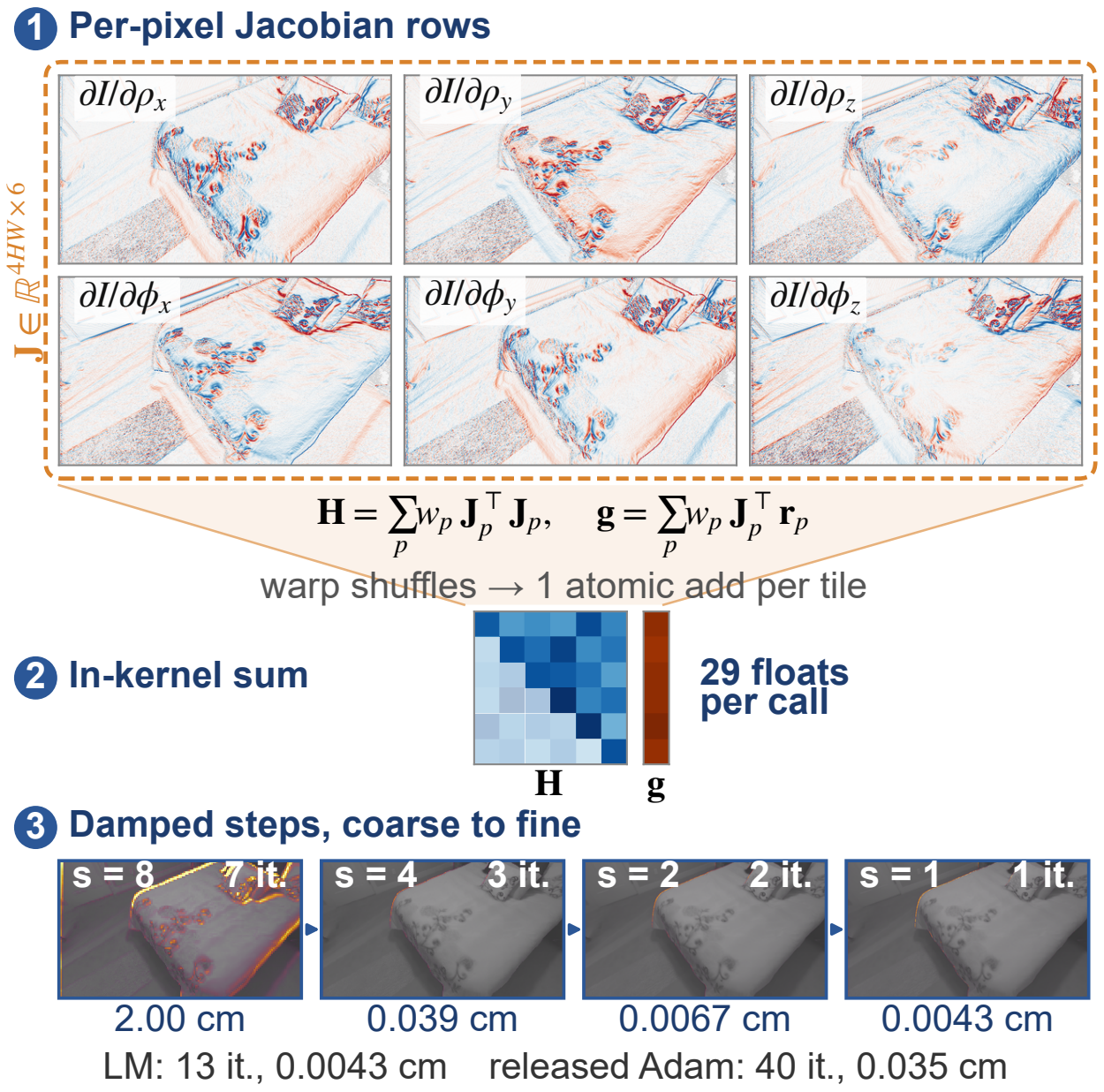

Figure 4. **Inside one tracking solve** (Replica apartment_0, development data, 2 cm / $1^\circ$ start). **(1)** Pose derivatives of the rendered colour along the six twist axes: the rows $\mathbf{J}_p$ that the kernel forms in registers and never stores. **(2)** The resulting $6 \times 6$ $\mathbf{H}$ and $\mathbf{g}$ of one call (log magnitude). **(3)** Colour residual at the start of each pyramid level, with pose error and LM iterations per level. The solve ends after 13 iterations at 0.0043 cm; the released Adam tracker reaches 0.035 cm after 40 iterations.

## 3.4. Mapping schedule and map step

**Released GauS-SLAM schedule.** GauS-SLAM tracks and maps local maps in a frontend process. Every closed local map is passed to a back-end process, which merges it into the global map and runs a fixed queue of map and pose steps (211 per local map in the released Replica configuration, 421 for TUM), each followed by a 0.1 s sleep; the frontend waits while more than one closed local map is queued [39].

**Non-blocking schedule (T1).** The frontend does not wait. The back-end takes a closed local map at once; if steps of the previous local map are pending, it first runs that map's essential steps (merge mapping, pruning and the map's own pose steps) and drops its covisible map and pose steps, which the schedule of the new local map draws again. Queued steps run without the sleep.

**Synchronisation-free map step (T2).** The camera setup is evaluated once and reused; depth normalisation and the mapping and pose losses are fused into one autograd node with an analytic backward and masked sums; the surfel parameters use a fused Adam update. Renders are bitwise identical to the released ones, and losses and gradients agree to floating-point rounding (Appendix B).

**MonoGS mapping.** InRaST-3DGS executes the MonoGS mapping algorithm with a faster implementation: batched multi-view rendering, GPU-cached cameras and targets, no host synchronisation and a fused Adam step. Forward renders and densification counters are bitwise identical to the upstream code; one mapping iteration takes 19.6 instead of 62.1 ms on Replica room0.

## 3.5. Optional appearance layer

Our surfel map is built for geometry and tracking, and renders real images less well. As an optional post-SLAM stage, InRaST + R3D converts each surfel into a 3D Gaussian with the same centre, opacity, rotation, in-plane scales and colour (third scale $0.1\times$ the smaller one) and refines this layer with MonoGS's colour refinement [29] at the fixed SLAM poses. Colour is rendered from the layer; depth, meshes and the trajectory remain those of the surfel map (Appendix F).

# 4. Experiments

## 4.1. Protocol

**Data.** Test set: Replica [37] room0–2 and office0–4 (Replica-8; 2000 frames each, $1200 \times 680$) and TUM RGB-D [38] fr1/desk, fr2/xyz and fr3/long_office_household (fr3/office) (TUM-3). All systems read the same copies.

**Selection protocol.** All design choices were made on development data disjoint from the test sets: non-test Replica scenes, including the four apartment scenes of Replica-HO4, and sequences from TUM RGB-D, ICL-NUIM [11] and ETH3D SLAM [35]. Where a choice was made between candidates, it was made on a separate held-out set, and each adopted method was run once on the test sets. The full protocol is given in Appendix H.

**Metrics and runs.** ATE is the RMSE of camera-centre errors over all frames after SE(3) Umeyama alignment [42] without scale, computed by the same code for every system. FPS is the number of input frames divided by the wall-clock time of the SLAM phase; each system and the system it builds on are timed over the same window (Table 1). InRaST runs in GauS-SLAM's multi-process (MP) mode, and InRaST-3DGS in single-process (SP) and MP modes. All runs use one exclusive GH200 GPU with 32 CPU cores, and our systems are run three times per sequence and mode.

**Baselines and comparisons.** Every baseline runs its released code and configuration in its default mode without tuning. We compare against rendering-based tracking; GS-ICP SLAM, Photo-SLAM and CaRtGS also build Gaussian maps but track with ICP or features, and are reported in Appendix K. We call one system's ATE *lower* or *higher* than another's if the means over the sequence set differ by more than $2\sqrt{\mathrm{SE}_1^2 + \mathrm{SE}_2^2}$, where $\mathrm{SE} = \sqrt{\sum_s \mathrm{sd}_s^2/n_s}/N$ is computed from the run-to-run deviation $\mathrm{sd}_s$ over $n_s$ runs on each of $N$ sequences; otherwise are *not distinguishable*.

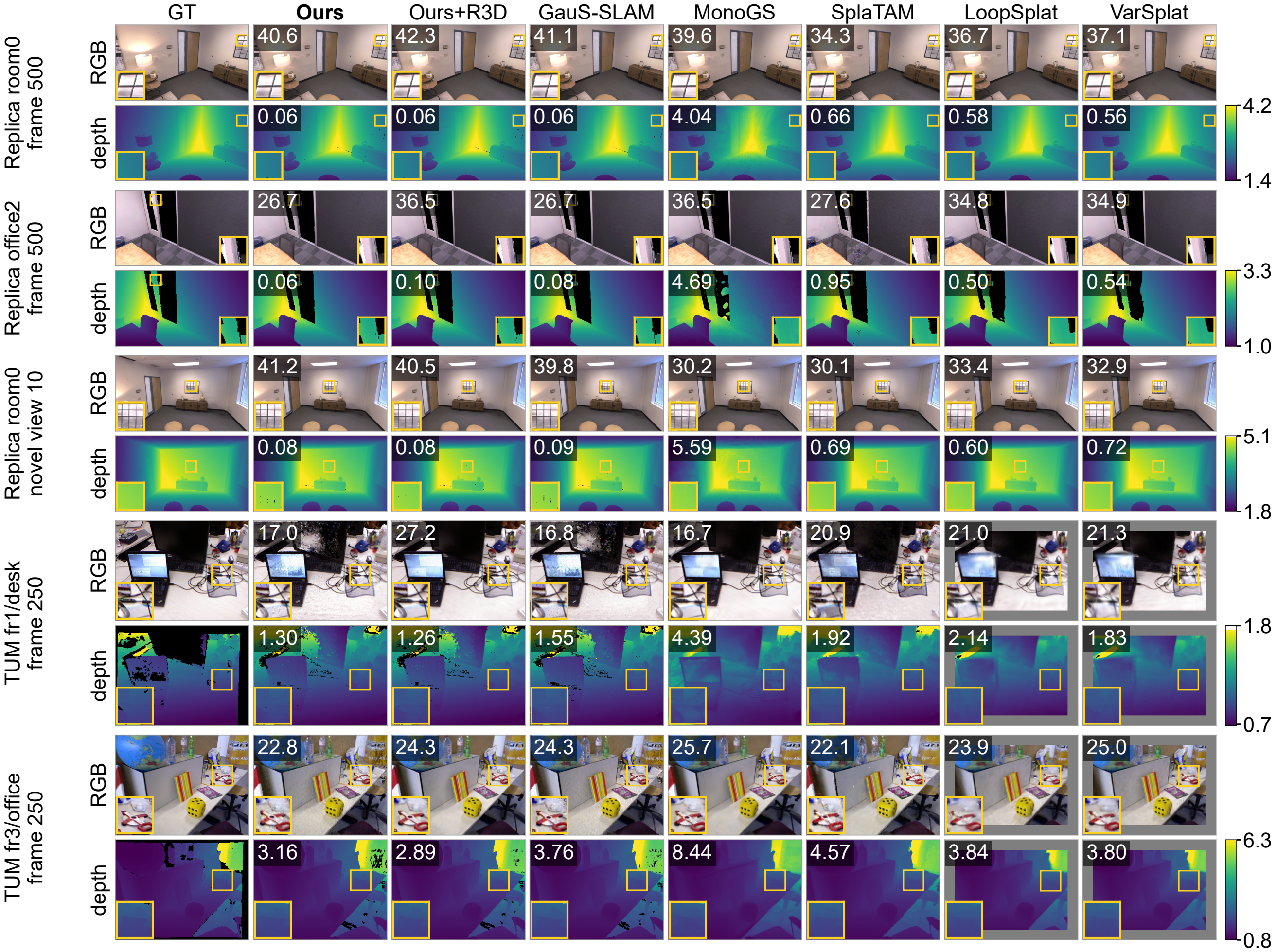

Figure 5. **Rendering on the test set.** Replica room0 and office2, a room0 novel view, and TUM fr1/desk and fr3/office. Corner numbers: PSNR (dB) for RGB, depth L1 (cm) for depth; depth colour bars in m. Insets magnify the yellow boxes; grey marks regions outside a system's image model. InRaST + R3D takes colour from the appearance layer and depth from the unchanged surfel map. For LoopSplat and VarSplat we show the stronger map of Table 3.

**Rendering and geometry.** One evaluator scores every system with its own renderer, image model and estimated poses, on the map at the end of SLAM (E) and after the system's own post-processing (P). No learned per-frame appearance (exposure, affine colour or embedding) is applied at evaluation. On Replica we report PSNR on 1,567 novel views offset from the trajectory (N-PSNR, observed pixels), depth L1 on every fifth frame, and mesh accuracy and completeness of TSDF-fused rendered depth against the culled Replica meshes [50]. On TUM RGB-D, where the systems use different image models, we report PSNR on every fifth frame both over each system's own image (P1) and over a region common to all systems (P2).

## 4.2. Trajectory accuracy and speed

Table 2 compares each system with the system it builds on, and Table 1 with all baselines; per-sequence results are in Appendix Tables 15 and 11. On TUM-3, all rendering-based systems except 2DGS-SLAM lie within 1.4–2.5 cm; InRaST is 0.15 cm (10 %) behind GauS-SLAM, mostly on fr3/office, while running $2.9\times$ faster.

**InRaST.** On Replica-8, InRaST has the lowest ATE of all systems, 0.0598 cm, $-10.5\,\%$ against GauS-SLAM and $-77\,\%$ or more against SplaTAM, LoopSplat, VarSplat, MonoGS and 2DGS-SLAM; it is lower than GauS-SLAM on 7 of 8 scenes. On TUM-3 its ATE of 1.656 cm is lower than that of SplaTAM, LoopSplat, VarSplat and 2DGS-SLAM ($-20$ to $-85\,\%$) and not distinguishable from MonoGS, a bit higher than GauS-SLAM, mainly fr3/office.

Table 1. Test set: all-frame SE(3) ATE (cm) and SLAM FPS on one GH200 GPU. Replica-8: mean over eight scenes; TUM-3: per sequence and mean; three runs each unless marked. Parentheses: speed-up over the system each of ours builds on (GauS-SLAM for InRaST, MonoGS for InRaST-3DGS). Pairwise relations: Table 21. $^b$Default multi-process mode. $^c$Every second frame. $^*$One run.

| | Replica-8 | | TUM-3 | | | | | |
| --- | --- | --- | --- | --- | --- | --- | --- | --- |
| System | ATE↓ | FPS↑ | fr1/desk | fr2/xyz | fr3/office | Avg↓ | FPS↑ | |
| 2DGS-SLAM [47]$^c$ | $17.718^*$ | 0.67 | $3.420^*$ | $2.559^*$ | $27.325^*$ | $11.101^*$ | 1.10 | |
| SplaTAM [21] | 0.387 | 0.29 | 1.892 | 1.542 | 2.807 | 2.081 | 0.28 | |
| LoopSplat [49] | 0.263 | 0.69 | 1.926 | 1.499 | 3.806 | 2.410 | 0.37 | |
| VarSplat [40] | 0.259 | 0.54 | 2.383 | 1.451 | 3.762 | 2.532 | 0.33 | |
| MonoGS [29]$^b$ | $0.683^*$ | 0.83 | **1.405** | 1.674 | <u>1.685</u> | <u>1.588</u> | 1.55 | |
| GauS-SLAM [39] | <u>0.0668</u> | 0.91 | 1.755 | **1.306** | **1.457** | **1.506** | 0.60 | |
| **InRaST-3DGS** (SP) | 0.288 | 1.53 (1.8×) | 1.463 | 1.377 | 1.958 | 1.600 | **6.04** | (3.9×) |
| **InRaST-3DGS** (MP) | 0.455 | **3.60** (4.3×) | <u>1.418</u> | 1.864 | 2.026 | 1.770 | <u>4.71</u> | (3.0×) |
| **InRaST** | **0.0598** | <u>1.95</u> (2.1×) | 1.817 | <u>1.321</u> | 1.829 | 1.656 | 1.71 | (2.9×) |

**InRaST-3DGS.** On Replica-8, InRaST-3DGS lowers MonoGS's ATE by 58 % (SP) and 33 % (MP); on TUM-3 it is not distinguishable from MonoGS and more accurate than SplaTAM, LoopSplat and VarSplat (−15 to −37 %).

**Speed.** Both systems are faster than the systems they build on in identical timing windows: InRaST by 2.14 and 2.85× over GauS-SLAM (−53 and −65 % time per frame) and InRaST-3DGS by 1.83–4.33× over MonoGS (−45 to −77 %). InRaST runs SLAM faster than all rendering-based baseline, by 2.1–6.7× on Replica-8 and 1.1–6.1× on TUM-3, and InRaST-3DGS reaches the highest FPS on both datasets (3.60 on Replica in MP, 6.04 on TUM in SP).

Table 2. Each of our systems against its host, i.e. the system whose back-end it keeps (test set; R: Replica-8, T: TUM-3). InRaST: host GauS-SLAM; 3DGS-SP/MP: InRaST-3DGS in SP/MP mode, host MonoGS. ATE in cm, FPS in an identical timing window. $\Delta$: difference of the set-mean ATE with bound $2\sqrt{\mathrm{SE}^2 + \mathrm{SE}^2_{\mathrm{host}}}$; better / black: within bound / worse.

| | | ATE (cm) | | | FPS | | |
| --- | --- | --- | --- | --- | --- | --- | --- |
| System | Set | Host | Ours | $\Delta$ / bound | Host | Ours | Speed-up |
| InRaST | R | 0.0668 | **0.0598** | −0.007 / 0.006 | 0.91 | **1.95** | **2.1**× |
| | T | **1.506** | 1.656 | +0.150 / 0.050 | 0.60 | **1.71** | **2.9**× |
| 3DGS-SP | R | 0.683 | **0.288** | −0.396 / 0.099 | 0.83 | **1.53** | **1.8**× |
| | T | 1.588 | 1.600 | +0.012 / 0.088 | 1.55 | **6.04** | **3.9**× |
| 3DGS-MP | R | 0.683 | **0.455** | −0.228 / 0.097 | 0.83 | **3.60** | **4.3**× |
| | T | 1.588 | 1.770 | +0.182 / 0.263 | 1.55 | **4.71** | **3.0**× |

## 4.3. Rendering and geometry

Table 3 lists rendering and geometry metrics; Fig. 5 shows renders and Fig. 6 (appendix) meshes.

**Replica.** InRaST keeps GauS-SLAM's geometry accuracy and raises its novel-view PSNR by 0.4 dB. The surfel systems have the highest novel-view PSNR and the most accurate meshes of all systems; the final colour refinement of the MonoGS back-end costs geometry (mesh accuracy 4.06 cm for MonoGS, 4.3–5.7 cm for InRaST-3DGS).

**TUM RGB-D.** The surfel maps are built for geometry and render real images less well: InRaST reaches 20.2 dB (P2), close to GauS-SLAM's 20.4 dB, while MonoGS-based maps reach 25.2–25.4 dB but with 4–5 times the depth error (10.7–12.3 against 2.57 cm for InRaST). The appearance layer removes this trade-off: InRaST + R3D reaches 25.7 dB (P2), the highest TUM-3 PSNR of the rendering-based systems and 0.3 dB above MonoGS, with the best SSIM and LPIPS (Appendix Table 14), while keeping the surfel depth (2.65 cm, −77 % against MonoGS). On Replica it stays above every baseline (38.8 dB).

**Cost.** The FPS in Table 1 excludes post-SLAM stages (Appendix Table 20). Including R3D, InRaST + R3D runs at 1.34 (Replica-8) and 1.35 FPS (TUM-3), still faster than GauS-SLAM, SplaTAM, LoopSplat, VarSplat and 2DGS-SLAM on both datasets, 1.76× faster than MonoGS on Replica-8 and on par with it on TUM-3. Per-baseline comparisons are in Table 21 (Appendix J).

# 5. Analysis

**Correctness.** The kernel's per-pixel Jacobian rows agree with a double-precision automatic-differentiation reference to a median relative error of at most $1.03 \times 10^{-5}$ (Appendix B).

**Where the time goes.** With the released schedule, the frontend waits longer for the back-end than it tracks (Table 4). T1 and T2 remove this wait and shorten the frontend map iteration, raising FPS by 1.69 and 2.49× at equal ATE; on a 500-frame prefix, T1 alone gives 1.33×, T2 alone 1.11× and both 1.82×.

**Long real sequences.** The TUM-3 gap to GauS-SLAM comes mostly from fr3/office, the longest test sequence (1.829 against 1.457 cm). On frozen local maps the LM tracker is at least as accurate per frame as the released Adam tracker (translation 7.15 against 7.66 mm); the gap arises in closed loop, where the full-resolution objective on real data is displaced from the ground-truth pose by at least 4.2 mm (0.017 mm on Replica). Appendix G.1 gives full analysis.

Table 3. Test-set rendering and geometry, scored by one evaluator without learned per-frame appearance (Sec. 4.1). 3DGS-SP/MP: InRaST-3DGS in SP/MP mode. Map: E = end of SLAM, P = after the system's own post-processing, R3D = our appearance layer (Sec. 3.5). Replica-8: novel-view PSNR (dB), depth L1 (cm), TSDF mesh accuracy and completion (cm) and completion ratio (%). TUM-3: PSNR (dB) in each system's own image (P1) and in a common region (P2), and depth L1 (cm). Mean ± SD over three runs where given. **Best**, <u>second best</u>. [1]One run. [b]Default multi-process mode; one run on Replica. [n]MonoGS keeps only its refined map. [g]Geometry of the E map. [c]Every second frame. [o]Flagged by the evaluator's over-fitting indicator. –: not evaluated.

| | | Replica-8 | | | | | TUM-3 | | |
|---|---|---|---|---|---|---|---|---|---|
| System | Map | N-PSNR↑ | Depth↓ | Acc.↓ | Compl.↓ | Ratio↑ | P1↑ | P2↑ | Depth↓ |
| 2DGS-SLAM [47][1,c] | E | 15.99 | 10.19 | 11.55 | 12.81 | 30.9 | 15.27 | – | 15.16 |
| MonoGS [29][b,n] | P | 31.70[1] | 4.85[1] | 4.06[1] | 4.55[1] | 78.6[1] | <u>24.47</u> ± 0.09 | <u>25.43</u> ± 0.11 | 11.43 |
| SplaTAM [21][1] | E | 30.40 | 0.48 | 1.50 | <u>3.25</u> | 88.0 | 21.52 | 21.80 | 3.34 |
| LoopSplat [49][1] | E[o] | 20.97 | 0.30 | 1.44 | **3.10** | <u>88.4</u> | 23.46 | 23.46 | 3.22 |
| LoopSplat [49][1] | P | 33.89 | 0.48 | <u>1.38</u> | **3.10** | **88.7** | 23.35 | 23.35 | 3.02 |
| VarSplat [40][1] | E[o] | 20.95 | 0.30 | 1.44 | **3.10** | <u>88.4</u> | 23.73 | 23.73 | 3.39 |
| VarSplat [40][1] | P | 33.85 | 0.47 | 1.39 | **3.10** | **88.7** | 23.38 | 23.38 | 2.97 |
| GauS-SLAM [39] | E | 37.63 ± 0.06 | <u>0.09</u> | **1.28** | 3.74 | 84.5 | 18.88[1] | – | 2.86[1] |
| GauS-SLAM [39] | P | 38.53 ± 0.08 | **0.08** | **1.28** | 3.68 | 84.8 | 19.31 ± 0.04 | 20.37 ± 0.05 | <u>2.65</u> |
| 3DGS-SP[1] | E | 32.43 | 2.68 | 4.34 | 4.57 | 79.0 | 17.82 | – | 5.94 |
| 3DGS-SP[1] | P | 33.75 | 5.24 | 5.66 | 4.94 | 75.9 | 24.18 | 25.15 | 11.82 |
| 3DGS-MP[1] | E | 31.88 | 1.30 | 2.55 | 3.51 | 87.4 | 17.88 | – | 6.44 |
| 3DGS-MP[1] | P | 32.29 | 4.74 | 3.94 | 4.57 | 79.2 | 24.31 | 25.21 | 12.29 |
| **InRaST** | E | 38.01 ± 0.15 | <u>0.09</u> | **1.28** | 3.68 | 84.7 | 19.06 ± 0.02 | – | <u>2.65</u> |
| **InRaST** | P | **38.95** ± 0.21 | **0.08** | **1.28** | 3.64 | 84.9 | 19.23 ± 0.05 | 20.23 ± 0.10 | **2.57** |
| **InRaST+R3D** | R3D | <u>38.82</u> ± 0.20 | 0.09[g] | 1.28[g] | 3.68[g] | 84.7[g] | **25.54** | **25.72** ± 0.07 | 2.65[g] |

Table 4. Where the frame time goes (development data, InRaST tracker in both columns; Replica-HO4: four scenes; TUM-2: fr1/desk2, fr3/structure_texture_far). Released: GauS-SLAM's schedule and map step; T1+T2: ours. Times per frame of the frontend.

| | Replica-HO4 | | TUM-2 | |
|---|---|---|---|---|
| | Released | T1+T2 | Released | T1+T2 |
| FPS↑ | 1.11 | **1.87** | 0.67 | **1.67** |
| ATE (cm) | 0.059 | 0.048 | 2.42 | 2.47 |
| Frame time (s) | 0.830 | **0.528** | 1.317 | **0.585** |
| tracking | 0.164 | 0.201 | 0.351 | 0.389 |
| mapping | 0.447 | 0.299 | 0.359 | 0.180 |
| waiting for back-end | 0.190 | **0** | 0.586 | **0** |
| Map iteration (ms) | 16.4 | **10.8** | 9.0 | **4.3** |

Table 5. Ablations on development data. Top: tracker on 240 fixed-map solves (Replica-HO4, starts up to 2 cm / $1^\circ$); success: final error below 0.05 cm; error and time are medians; speed-up against the released Adam tracker. Bottom: mapping schedule of InRaST, FPS relative to the released schedule on a 500-frame prefix, and on full sequences of Replica-HO4 / TUM.

| Tracker (fixed map) | Success | Error (cm) | Time (ms) | Speed-up |
|---|---|---|---|---|
| LM in rasteriser (ours) | **100.0 %** | <u>0.0052</u> | 224 | **2.3**× |
| w/o pyramid | 8.0 % | 0.67 | 220 | – |
| Adam, 40 it. (released) | 66.7 % | 0.0080 | 506 | 1.0× |
| Adam, 120 it. | <u>93.8 %</u> | **0.0046** | 1520 | 0.3× |
| Schedule | | | | FPS ratio |
| Released | | | | 1.00× |
| T1 only (non-blocking) | | | | <u>1.33×</u> |
| T2 only (sync-free map step) | | | | 1.11× |
| T1 + T2 (ours) | | | | **1.82**× |
| full sequences | | | | 1.69× / 2.49× |

## 6. Conclusion

A Levenberg–Marquardt tracker that accumulates its normal equations inside the rasteriser, together with a non-blocking mapping schedule, makes two rendering-based Gaussian-splatting SLAM systems 1.8–4.3× faster while keeping their maps and mapping. On MonoGS's 3D Gaussians, SLAM runs 3.9× faster on TUM RGB-D at the same trajectory error, and faster with a lower error on Replica. On GauS-SLAM's 2D surfels, it runs 2.1 and 2.9× faster, with a 10 % lower error on Replica and a 0.15 cm higher error on TUM RGB-D, where long sequences dominate. The surfel system is faster than every rendering-based baseline and has the highest Replica novel-view PSNR; with the optional appearance layer it also renders TUM RGB-D best. Both systems remain below real time, which leaves the mapping back-end as the next target.

**LLM Usage Declaration*** We used an LLM-based assistant: Polishing the paper writing. The research idea, the experimental design and all decisions were made by the authors, who reviewed and verified every result, figure and sentence. All reported numbers come from our own runs and evaluation code.

## References

[1] Xuanhua Chen, Yunzhou Zhang, Zhiyao Zhang, Guoqing Wang, Bin Zhao, and Xingshuo Wang. VSS-SLAM: voxelized surfel splatting for geometally accurate SLAM. In *IEEE International Conference on Robotics and Automation, ICRA 2025, Atlanta, GA, USA, May 19-23, 2025*, pages 139–145. IEEE, 2025. 2

[2] Tong Cui, Jiawei Hao, Jie Yang, Meng Zhang, Wenhao Yan, and Kairu Li. 2d-s$^3$lam: 2d semantic surfel splatting for high-fidelity dense slam. In *2026 9th International Conference on Advanced Algorithms and Control Engineering (ICAACE)*, pages 1152–1156, 2026. 2

[3] Jakob Engel, Vladlen Koltun, and Daniel Cremers. Direct sparse odometry. *IEEE Transactions on Pattern Analysis and Machine Intelligence*, 40(3):611–625, 2018. 2

[4] Ruoyu Fan, Yu-Hui Wen, Tao Zhang, Long Zeng, and Yong-Jin Liu. S$^3$lam: Surfel splatting SLAM for geometrically accurate tracking and mapping. In *IEEE International Conference on Robotics and Automation, ICRA 2026, Vienna, Austria, June 1-5, 2026*, pages 18069–18076. IEEE, 2026. 2, 4, 1

[5] Kun Fang, Pengtao Lv, Chenxia Wan, Cheng Yuan, and Qinghui Zhang. 2d gaussian primitive SLAM: real-time dense SLAM with 2d gaussian primitives. *Neurocomputing*, 671:132722, 2026. 2

[6] Dapeng Feng, Zhiqiang Chen, Yizhen Yin, Shipeng Zhong, Yuhua Qi, and Hongbo Chen. Cartgs: Computational alignment for real-time gaussian splatting SLAM. *IEEE Robotics Autom. Lett.*, 10(5):4340–4347, 2025. 2, 14

[7] Nicholas Fry, Eric Dexheimer, Kirill Mazur, Paul H. J. Kelly, and Andrew J. Davison. Triangle splatting SLAM. In *Computer Vision - ECCV 2026 - 19th European Conference, Malmö, Sweden, September 8-12, 2026, Proceedings, Part LVI*, pages 215–232. Springer, 2026. 2

[8] Emanuele Giacomini, Luca Di Giammarino, Lorenzo De Rebotti, Giorgio Grisetti, and Martin R. Oswald. Splatloam: Gaussian splatting lidar odometry and mapping. In *IEEE/CVF International Conference on Computer Vision, ICCV 2025, Honolulu, HI, USA, October 19-25, 2025*, pages 27630–27639. IEEE, 2025. 2

[9] Xiangfei Guo, Hao Shi, Yufan Zhang, Zhonghua Yi, Yongqi Mao, Xiaoting Yin, and Kaiwei Wang. Cube-splat: High-fidelity 360$^\circ $ gaussian splatting SLAM via cubemap factorization and adjoint-consistent optimization. In *Computer Vision - ECCV 2026 - 19th European Conference, Malmö, Sweden, September 8-12, 2026, Proceedings, Part LIII*, pages 213–231. Springer, 2026. 2

[10] Seongbo Ha, Jiung Yeon, and Hyeonwoo Yu. RGBD GS-ICP SLAM. In *Computer Vision - ECCV 2024 - 18th European Conference, Milan, Italy, September 29-October 4, 2024, Proceedings, Part XXXVI*, pages 180–197. Springer, 2024. 2, 14

[11] Ankur Handa, Thomas Whelan, John McDonald, and Andrew J. Davison. A benchmark for RGB-D visual odometry, 3d reconstruction and SLAM. In *2014 IEEE International Conference on Robotics and Automation, ICRA 2014, Hong Kong, China, May 31 - June 7, 2014*, pages 1524–1531. IEEE, 2014. 5

[12] Lukas Höllein, Aljaz Bozic, Michael Zollhöfer, and Matthias Nießner. 3dgs-lm: Faster gaussian-splatting optimization with levenberg-marquardt. In *IEEE/CVF International Conference on Computer Vision, ICCV 2025, Honolulu, HI, USA, October 19-25, 2025*, pages 26740–26750. IEEE, 2025. 2

[13] Sheng Hong, Chunran Zheng, Yishu Shen, Changze Li, Fu Zhang, Tong Qin, and Shaojie Shen. GS-LIVO: real-time lidar, inertial, and visual multisensor fused odometry with gaussian mapping. *IEEE Trans. Robotics*, 41:4253–4268, 2025. 2

[14] Roger Hsiao, Yuchen Fang, Xiangru Huang, Ruilong Li, Hesam Rabeti, Zan Gojcic, Javad Lavaei, James Demmel, and Yakun Sophia Shao. 3dgs$^2$-tr: Scalable second-order trust-region method for 3d gaussian splatting. *CoRR*, abs/2602.00395, 2026. 2

[15] Pengchong Hu and Zhizhong Han. SGAD-SLAM: splatting gaussians at adjusted depth for better radiance fields in RGBD SLAM. In *IEEE/CVF Conference on Computer Vision and Pattern Recognition, CVPR 2026, Denver, CO, USA, June 3-7, 2026*, pages 18934–18945. Computer Vision Foundation, 2026. 14

[16] Binbin Huang, Zehao Yu, Anpei Chen, Andreas Geiger, and Shenghua Gao. 2d gaussian splatting for geometrically accurate radiance fields. In *ACM SIGGRAPH 2024 Conference Papers, SIGGRAPH 2024, Denver, CO, USA, 27 July 2024-1 August 2024*. ACM, 2024. 2, 3, 1

[17] Huajian Huang, Longwei Li, Hui Cheng, and Sai-Kit Yeung. Photo-slam: Real-time simultaneous localization and photorealistic mapping for monocular, stereo, and RGB-D cameras. In *IEEE/CVF Conference on Computer Vision and Pattern Recognition, CVPR 2024, Seattle, WA, USA, June 16-22, 2024*, pages 21584–21593. IEEE, 2024. 2, 14

[18] Peter J. Huber. Robust Estimation of a Location Parameter. *The Annals of Mathematical Statistics*, 35(1):73 – 101, 1964. 2, 4

[19] Bingbing Jiang, Zhe Chen, Wenlong Wang, and Lihong Ma. GAD-SLAM: 2d gaussian splatting SLAM via active densification. *Displays*, 94:103476, 2026. 2

[20] Sangwoo Jung, Di Deng, Jiahui Fu, Laura Herlant, Ayoung Kim, and Yafei Hu. Romo-gs: Efficient online 3d gaussian splatting for robot mapping via exposure-integrated motion blur, 2026. 2

[21] Nikhil Varma Keetha, Jay Karhade, Krishna Murthy Jatavallabhula, Gengshan Yang, Sebastian A. Scherer, Deva Ramanan, and Jonathon Luiten. Splatam: Splat, track & map 3d gaussians for dense RGB-D SLAM. In *IEEE/CVF Conference on Computer Vision and Pattern Recognition, CVPR 2024, Seattle, WA, USA, June 16-22, 2024*, pages 21357–21366. IEEE, 2024. 2, 7, 8, 14

[22] Bernhard Kerbl, Georgios Kopanas, Thomas Leimkühler, and George Drettakis. 3d gaussian splatting for real-time radiance field rendering. *ACM Trans. Graph.*, 42(4):139:1–139:14, 2023. 2

[23] Christian Kerl, Jürgen Sturm, and Daniel Cremers. Dense visual SLAM for RGB-D cameras. In *2013 IEEE/RSJ International Conference on Intelligent Robots and Systems, IROS 2013, Tokyo, Japan, November 3-7, 2013*, pages 2100–2106. IEEE, 2013. 2

[24] Christian Kerl, Jürgen Sturm, and Daniel Cremers. Robust odometry estimation for RGB-D cameras. In *2013 IEEE International Conference on Robotics and Automation, Karlsruhe, Germany, May 6-10, 2013*, pages 3748–3754. IEEE, 2013. 2, 4

[25] Georg Klein and David William Murray. Parallel tracking and mapping for small AR workspaces. In *Sixth IEEE/ACM International Symposium on Mixed and Augmented Reality, ISMAR 2007, 13-16 November 2007, Nara, Japan*, pages 225–234. IEEE Computer Society, 2007. 2

[26] Lei Lan, Tianjia Shao, Zixuan Lu, Yu Zhang, Chenfanfu Jiang, and Yin Yang. 3dgs2: Near second-order converging 3d gaussian splatting. In *Proceedings of the Special Interest Group on Computer Graphics and Interactive Techniques Conference, SIGGRAPH Conference Papers 2025, Vancouver, BC, Canada, August 10-14, 2025*, pages 99:1–99:10. ACM, 2025. 2

[27] Saswat Subhajyoti Mallick, Rahul Goel, Bernhard Kerbl, Markus Steinberger, Francisco Vicente Carrasco, and Fernando De la Torre. Taming 3dgs: High-quality radiance fields with limited resources. In *SIGGRAPH Asia 2024 Conference Papers, SA 2024, Tokyo, Japan, December 3-6, 2024*, pages 2:1–2:11. ACM, 2024. 2

[28] Donald W. Marquardt. An algorithm for least-squares estimation of nonlinear parameters. *Journal of the Society for Industrial and Applied Mathematics*, 11(2):431–441, 1963. 2

[29] Hidenobu Matsuki, Riku Murai, Paul H. J. Kelly, and Andrew J. Davison. Gaussian splatting slam. In *2024 IEEE/CVF Conference on Computer Vision and Pattern Recognition (CVPR)*, pages 18039–18048, 2024. 2, 3, 4, 5, 7, 8, 14

[30] Hidenobu Matsuki, Gwangbin Bae, and Andrew J. Davison. 4dtam: Non-rigid tracking and mapping via dynamic surface gaussians. In *IEEE/CVF Conference on Computer Vision and Pattern Recognition, CVPR 2025, Nashville, TN, USA, June 11-15, 2025*, pages 26921–26932. Computer Vision Foundation / IEEE, 2025. 2, 4, 1

[31] Abdoullah Ndoye, Amaury Nègre, Nicolas Marchand, and Franck Ruffier. Vigs-fusion: Fast gaussian splatting SLAM processed onboard a small quadrirotor. In *IEEE International Conference on Advanced Robotics, ICAR 2025, San Juan, Argentina, December 2-5, 2025*, pages 876–883. IEEE, 2025. 2

[32] Richard A. Newcombe, Shahram Izadi, Otmar Hilliges, David Molyneaux, David Kim, Andrew J. Davison, Pushmeet Kohli, Jamie Shotton, Steve Hodges, and Andrew W. Fitzgibbon. Kinectfusion: Real-time dense surface mapping and tracking. In *10th IEEE International Symposium on Mixed and Augmented Reality, ISMAR 2011, Basel, Switzerland, October 26-29, 2011*, pages 127–136. IEEE Computer Society, 2011. 2

[33] Hamza Pehlivan, Andrea Boscolo Camiletto, Lin Geng Foo, Marc Habermann, and Christian Theobalt. Matrix-free second-order optimization of gaussian splats with residual sampling. In *International Conference on 3D Visio, 3DV 2026, Vancouver, BC, Canada, March 20-23, 2026*, pages 18–28. IEEE, 2026. 2

[34] Zhexi Peng, Tianjia Shao, Yong Liu, Jingke Zhou, Yin Yang, Jingdong Wang, and Kun Zhou. RTG-SLAM: real-time 3d reconstruction at scale using gaussian splatting. In *ACM SIGGRAPH 2024 Conference Papers, SIGGRAPH 2024, Denver, CO, USA, 27 July 2024- 1 August 2024*. ACM, 2024. 2

[35] Thomas Schöps, Torsten Sattler, and Marc Pollefeys. BAD SLAM: bundle adjusted direct RGB-D SLAM. In *IEEE Conference on Computer Vision and Pattern Recognition, CVPR 2019, Long Beach, CA, USA, June 16-20, 2019*, pages 134–144. Computer Vision Foundation / IEEE, 2019. 5

[36] Jash Shah. 3D Gaussian Splatting meets Factor Graph SLAM. GTSAM blog, https://gtsam.org/2026/08/04/gaussian-splatting-slam.html, 2026. Blog post dated 2026-08-04; page presence and title verified by web search 2026-10-22; code: github.com/jashshah999/gtsam-splatfactors. 2

[37] Julian Straub, Thomas Whelan, Lingni Ma, Yufan Chen, Erik Wijmans, Simon Green, Jakob J. Engel, Raul Mur-Artal, Carl Yuheng Ren, Shobhit Verma, Anton Clarkson, Mingfei Yan, Brian Budge, Yajie Yan, Xiaqing Pan, June Yon, Yuyang Zou, Kimberly Leon, Nigel Carter, Jesus Briales, Tyler Gillingham, Elias Mueggler, Luis Pesqueira, Manolis Savva, Dhruv Batra, Hauke M. Strasdat, Renzo De Nardi, Michael Goesele, Steven Lovegrove, and Richard A. Newcombe. The replica dataset: A digital replica of indoor spaces. *CoRR*, abs/1906.05797, 2019. 5

[38] Jürgen Sturm, Nikolas Engelhard, Felix Endres, Wolfram Burgard, and Daniel Cremers. A benchmark for the evaluation of RGB-D SLAM systems. In *2012 IEEE/RSJ International Conference on Intelligent Robots and Systems, IROS 2012, Vilamoura, Algarve, Portugal, October 7-12, 2012*, pages 573–580. IEEE, 2012. 5

[39] Yongxin Su, Lin Chen, Kaiting Zhang, Ziping Yu, Chenfeng Hou, and Zhongliang Zhao. Gaus-slam: Dense RGB-D SLAM with gaussian surfels. *IEEE Robotics Autom. Lett.*, 11(3):3390–3397, 2026. 2, 3, 5, 7, 8, 1, 14

[40] Anh Thuan Tran and Jana Kosecka. Varsplat: Uncertainty-aware 3d gaussian splatting for robust RGB-D SLAM. In *IEEE/CVF Conference on Computer Vision and Pattern Recognition, CVPR 2026, Denver, CO, USA, June 3-7, 2026*, pages 26072–26082. Computer Vision Foundation, 2026. 7, 8, 14

[41] Bill Triggs, Philip F. McLauchlan, Richard I. Hartley, and Andrew W. Fitzgibbon. Bundle adjustment - A modern synthesis. In *Vision Algorithms: Theory and Practice, International Workshop on Vision Algorithms, held during ICCV '99, Corfu, Greece, September 21-22, 1999, Proceedings*, pages 298–372. Springer, 1999. 2

[42] Shinji Umeyama. Least-squares estimation of transformation parameters between two point patterns. *IEEE Trans. Pattern Anal. Mach. Intell.*, 13(4):376–380, 1991. 5

[43] Chi Yan, Delin Qu, Dan Xu, Bin Zhao, Zhigang Wang, Dong Wang, and Xuelong Li. GS-SLAM: dense visual SLAM with 3d gaussian splatting. In *IEEE/CVF Conference on Computer Vision and Pattern Recognition, CVPR 2024, Seattle, WA, USA, June 16-22, 2024*, pages 19595–19604. IEEE, 2024. 2

[44] Weiqing Yan, Tianhao Xie, Liang Liao, Wujie Zhou, and Chang Tang. Geo2dgs-slam: Geometry-driven slam with 2d gaussian splatting. *CAAI Transactions on Intelligence Technology*, 11(5):1360–1374, 2026. 2

[45] Vladimir Yugay, Yue Li, Theo Gevers, and Martin R. Oswald. Gaussian-slam: Photo-realistic dense SLAM with gaussian splatting. *CoRR*, abs/2312.10070, 2023. 2

[46] Hexu Zhao, Haoyang Weng, Daohan Lu, Ang Li, Jinyang Li, Aurojit Panda, and Saining Xie. On scaling up 3d gaussian splatting training. In *The Thirteenth International Conference on Learning Representations, ICLR 2025, Singapore, April 24-28, 2025*. OpenReview.net, 2025. 2

[47] Xingguang Zhong, Yue Pan, Liren Jin, Marija Popovic, Jens Behley, and Cyrill Stachniss. Globally consistent RGB-D SLAM with 2-d gaussian splatting. *IEEE Trans. Robotics*, 42:2360–2380, 2026. 2, 4, 7, 8, 1, 14

[48] Zelin Zhou, Shichuang Nie, Saurav Uprety, and Hongzhou Yang. GS-GVINS: A tightly-integrated gnss-visual-inertial navigation system augmented by 3d gaussian splatting. *IEEE Access*, 13:125817–125829, 2025. 2

[49] Liyuan Zhu, Yue Li, Erik Sandström, Shengyu Huang, Konrad Schindler, and Iro Armeni. Loopsplat: Loop closure by registering 3d gaussian splats. In *International Conference on 3D Vision, 3DV 2025, Singapore, March 25-28, 2025*, pages 156–167. IEEE, 2025. 2, 3, 7, 8, 14

[50] Zihan Zhu, Songyou Peng, Viktor Larsson, Weiwei Xu, Hujun Bao, Zhaopeng Cui, Martin R. Oswald, and Marc Pollefeys. NICE-SLAM: neural implicit scalable encoding for SLAM. In *IEEE/CVF Conference on Computer Vision and Pattern Recognition, CVPR 2022, New Orleans, LA, USA, June 18-24, 2022*, pages 12776–12786. IEEE, 2022. 6, 14

# InRaST: Accelerating Gaussian-Splatting SLAM with In-Rasteriser Second-Order Tracking

Supplementary Material

## Additional visualisations

This section extends the figures of the main paper. Fig. 6 shows the meshes behind Table 3; Figs. 7 and 8 show the trajectories of every test sequence behind Table 1; Fig. 13 the novel-view renders of every Replica test scene behind Table 3; Fig. 9 the effect of the appearance layer (Sec. 3.5); Fig. 10 speed against accuracy and the frame-time breakdown of Table 4; Figs. 11 and 12 the fixed-map convergence of Fig. 3 per scene and per start type.

## A. Derivations

**Tangent of the ray–surfel intersection.** In camera coordinates, a surfel maps its local homogeneous coordinates $\mathbf{q} = (u, v, 1)^\top$ to the image by $\mathbf{M} = \tilde{\mathbf{K}}\,[\,s_u\mathbf{t}_u,\ s_v\mathbf{t}_v,\ \boldsymbol{\mu}\,]$, so that $\mathbf{M}\mathbf{q} = (xw, yw, w)^\top$ for the pixel $(x, y)$ it covers, where $\tilde{\mathbf{K}}$ is the pinhole matrix with the rasteriser's pixel convention [16]. With $\mathbf{m}_k^\top$ the rows of $\mathbf{M}$, $\mathbf{h}_x = x\,\mathbf{m}_3 - \mathbf{m}_1$ and $\mathbf{h}_y = y\,\mathbf{m}_3 - \mathbf{m}_2$, the intersection satisfies $\mathbf{h}_x^\top\mathbf{q} = \mathbf{h}_y^\top\mathbf{q} = 0$, hence $\mathbf{k} = \mathbf{h}_x \times \mathbf{h}_y$, $(u, v) = (k_1/k_3,\, k_2/k_3)$ and $z = \mathbf{m}_3^\top\mathbf{q}$. Under $\boldsymbol{\tau}$ (one axis at a time),

$$\delta\mathbf{M} = \tilde{\mathbf{K}}\,[\,s_u\,\boldsymbol{\phi} \times \mathbf{t}_u,\ s_v\,\boldsymbol{\phi} \times \mathbf{t}_v,\ \boldsymbol{\rho} + \boldsymbol{\phi} \times \boldsymbol{\mu}\,], \tag{3}$$

$$\delta\mathbf{k} = \delta\mathbf{h}_x \times \mathbf{h}_y + \mathbf{h}_x \times \delta\mathbf{h}_y, \tag{4}$$

$$\begin{pmatrix} \delta u \\ \delta v \end{pmatrix} = \frac{1}{k_3^2} \begin{pmatrix} \delta k_1 k_3 - k_1 \delta k_3 \\ \delta k_2 k_3 - k_2 \delta k_3 \end{pmatrix}, \tag{5}$$

$$\delta z = \delta\mathbf{m}_3^\top\mathbf{q} + \mathbf{m}_3^\top(\delta u, \delta v, 0)^\top, \tag{6}$$

$$\delta G = -G\,(u\,\delta u + v\,\delta v), \tag{7}$$

with $G = \exp(-(u^2 + v^2)/2)$. In the screen-space low-pass branch the tangent of the projected centre follows from $\delta\boldsymbol{\mu}$. Then $\delta\alpha_i = o_i\,\delta\hat{G}_i$, and $\delta\alpha_i = 0$ where $\alpha_i$ is clamped. This is the analytic 2DGS pose derivative of [4, 30, 47] written for the released rasteriser's intersection.

**Compositing tangents.** With $w_i = \alpha_i T_i$: $\delta T_{i+1} = (1 - \alpha_i)\,\delta T_i - T_i\,\delta\alpha_i$, $\delta w_i = \delta\alpha_i\,T_i + \alpha_i\,\delta T_i$, $\delta A = -\delta T_{\text{final}}$, $\delta C = \sum_i \mathbf{c}_i\,\delta w_i$, and for the depth moments $D_1 = \sum_i w_i z_i$, $D_2 = \sum_i w_i z_i^2$: $\delta D_1 = \sum_i(\delta w_i z_i + w_i \delta z_i)$, $\delta D_2 = \sum_i(\delta w_i z_i^2 + 2 w_i z_i \delta z_i)$. The running median is $m = z_k$ for the first $k$ with $T_{k+1} < 0.5$, and $\delta m = \delta z_k$ with $k$ fixed. GauS-SLAM's surface-aware depth is a function of these running quantities [39]; its tangent follows by the chain rule, and $\delta\hat{D} = (\delta D - \hat{D}\,\delta A)/(A + \epsilon)$. Each thread carries the tangents of $T$, $D_1$, $D_2$, $m$ and the three colour sums for six axes (42 scalars) and needs no per-intersection storage. The discrete decisions (list membership, skip at $\alpha < 1/255$, clamp, early stop, low-pass branch, median index) are those of the forward pass at the current pose; the rows are the derivative of the event-frozen rendering.

**Centred depth moments.** In single precision the surface-aware variance $(D_2 - 2D_1 m)/(1 - T) + m^2$ cancels catastrophically. With $r_0$ the depth of the first contributor, the kernel accumulates $D^c = \sum_i w_i(z_i - r_0)$ and $D_2^c = \sum_i w_i(z_i - r_0)^2$ and evaluates

$$V = (m - r_0)^2 + \frac{D_2^c - 2(m - r_0)D^c}{1 - T}, \qquad \hat{D} = \frac{r_0 A + D^c}{A + \epsilon}, \tag{8}$$

which is algebraically identical (with $A = 1 - T$). The raw-moment single-precision build had a median relative error of $3.5 \times 10^{-3}$ to $8.7 \times 10^{-3}$ in the depth rows, the centred build $7 \times 10^{-6}$ to $1.03 \times 10^{-5}$ (dev).

## B. Verification

All checks in this section use development data.

**Tracker kernel.** Table 6 lists the per-pixel agreement of the kernel with a double-precision automatic-differentiation reference (16 cases: 8 ground-truth-pose maps of Replica-HO4 × {ground-truth, perturbed} pose; 989–1006 pixels each, chosen where finite differences are smooth) and Table 7 the whole-image gradient. Contributors per pixel have a median of 24–32; the surface-aware term is active in 99.69–99.96 % of the masked pixels.

Table 6. Per-pixel Jacobian rows vs a double-precision reference (relative error; dev).

| Channel | f32 median | f32 p95 (max) | f64 median (max) | f64 p95 (max) |
| --- | --- | --- | --- | --- |
| normalised depth | 7.0e-6 – 1.03e-5 | 4.03e-5 | 2.45e-8 | 3.98e-8 |
| colour | 2.0e-6 – 6.0e-6 | 4.75e-5 | 2.48e-8 | 3.61e-8 |
| opacity $A$ | 3.3e-7 – 5.8e-7 | 3.30e-6 | 2.45e-8 | 4.11e-8 |

**Released path unchanged.** With the tracker key absent, the patched tree and the released tree differ by at most 0.85 mm in camera centre over 300 frames of apartment_2, against 0.91 mm between two runs of the released tree (pre-registered criterion: at most twice that); no pair of runs is bitwise equal, because the released system is not bitwise repeatable.

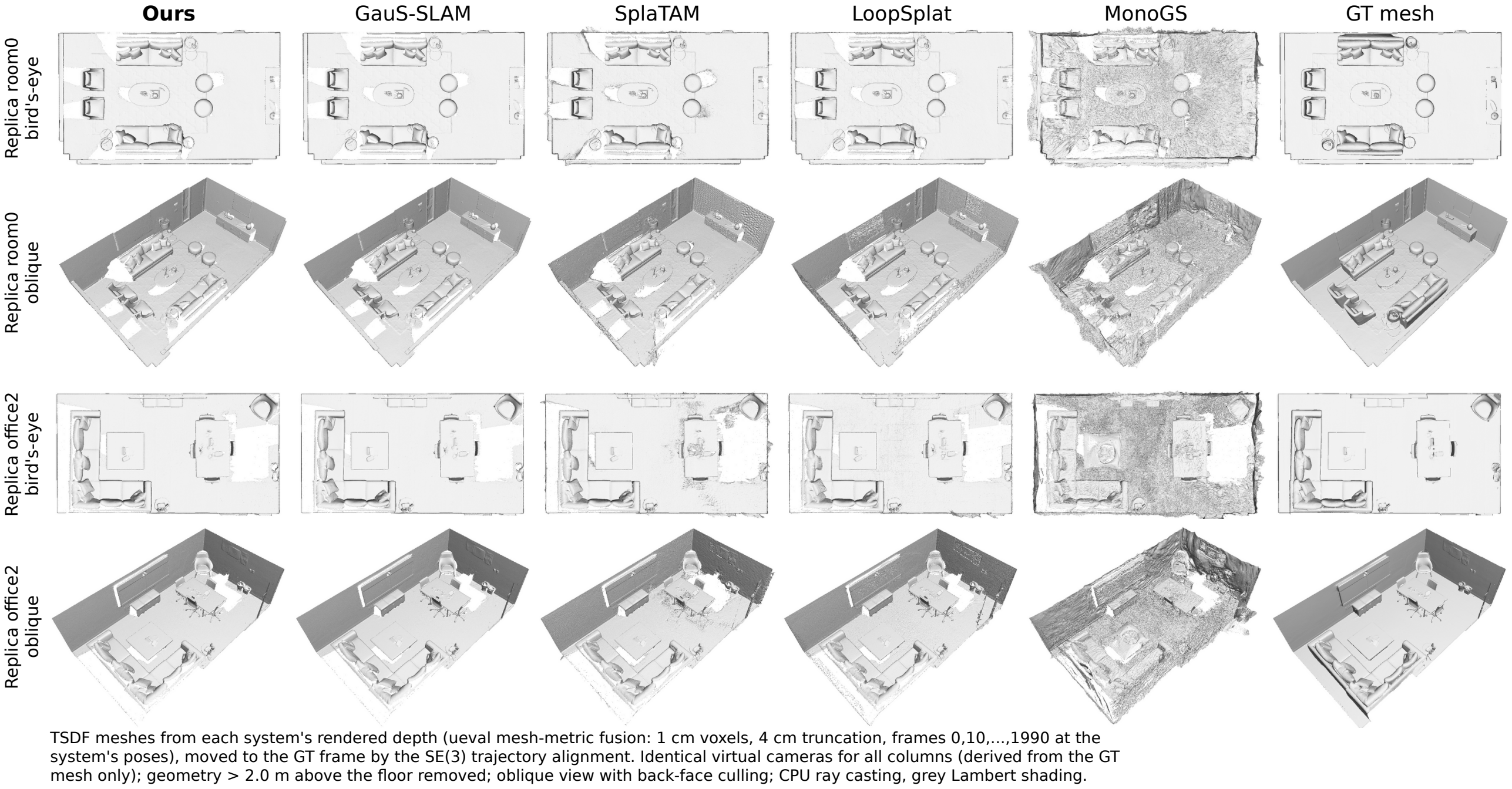

Figure 6. TSDF meshes fused from rendered depth with the evaluator's own fusion (Replica room0 and office2, TUM fr3/office), shown from identical virtual cameras derived from the ground-truth mesh and trajectory (bird's-eye and oblique views, grey shading, geometry more than 2 m above the floor removed). Per-panel numbers are not metrics; metrics are in Table 3.

Table 7. Whole-image gradient of the tracking objective (8 maps; relative error min / median / max; dev).

| Comparison | rel. error |
| --- | --- |
| kernel (f32) vs event-frozen f64 finite difference | 1.21e-5 / 1.22e-4 / 3.12e-2 |
| kernel (f64) vs the same | 1.21e-5 / 1.22e-4 / 3.12e-2 |
| kernel vs finite difference, in-list decisions free | 3.8e-2 / 8.4e-2 / 3.4e-1 |
| kernel vs finite difference of the released forward ($h = 10^{-4}$) | 5.6e-2 / 1.08e-1 / 2.06e-1 |
| GauS-SLAM released backward vs exact event-frozen gradient | 1.62e-2 / 2.44e-2 / 3.28e-2 |

**Scheduling and map step (T1, T2).** A static check folds every guarded hook to its key-off value and compares the syntax trees of the patched released files with the original ones (identical for the four patched files; an unguarded edit is rejected); the flattened configurations differ only in the throughput keys. Renders with the cached camera set-up are bitwise equal to the released ones; the fused loss node agrees with the released autograd loss to $8.1 \times 10^{-8}$ (relative) and its gradients to $1.8 \times 10^{-6}$ (relative $L_2$) for every parameter group; one fused Adam step differs from the released update by at most $4.8 \times 10^{-7}$ (absolute).

**Fixed-map solves.** Table 8 lists the fixed-map test summarised in Fig. 3 and Table 5.

Table 8. Fixed-map camera solves on 8 ground-truth-pose maps of Replica-HO4 (dev). Success: final error $< 0.05$ cm and $< 0.05^\circ$. Time relative to the released 40-iteration Adam tracker on the same solves. P5 is the development predecessor of the frozen setting (Sec. 5).

| Starts ($n$) | Solver | Med. err. cm | Max cm | Success | Time | ms |
| --- | --- | --- | --- | --- | --- | --- |
| perturbed (240) | Adam, 40 it. (released) | 0.0076 | 2.199 | 65.8 % | 1 | 513 |
| | LM P5 | 0.0047 | 0.015 | 100 % | 0.398 | 194 |
| | LM, finest level only | 0.798 | 2.880 | 2.5 % | 0.430 | 216 |
| GT const. vel. (20) | Adam, 40 it. (released) | 0.0037 | 0.008 | 100 % | 1 | 513 |
| | LM P5 | 0.0050 | 0.013 | 100 % | 0.235 | 125 |

**Verification of the surfel tracker (dev).** On 8 local maps built at ground-truth poses by GauS-SLAM's mapping code (0.83–1.13 M surfels) and 16 poses, the single-precision kernel's per-pixel rows agree with a double-precision automatic-differentiation reference to a median relative error of at most $1.03 \times 10^{-5}$ for the normalised depth, and the double-precision build to $2.5 \times 10^{-8}$; renders of the tracking path are bitwise identical to GauS-SLAM's on 80 of 80 poses. Against a double-precision finite difference with all discrete decisions frozen, the whole-image gradient has a median relative error of $1.2 \times 10^{-4}$; when the decisions inside the surfel lists are left free, the finite-difference slope differs by 4–34 %: the objective has a discrete-event component that no smooth Jacobian contains. The rows are exact only up to discrete compositing events. GauS-SLAM's released backward differs from the exact event-frozen gradient by 1.6–3.3 % (cosine $\geq 0.99989$). One forward pass takes 3.3–4.1 ms and the kernel 8.9–12.9 ms at $1200 \times 680$; on fixed maps P5 converges in 240 of 240 perturbed solves (released Adam: 65.8 %) in 0.40 of the time, and in 2.5 % without the pyramid (Appendix B).

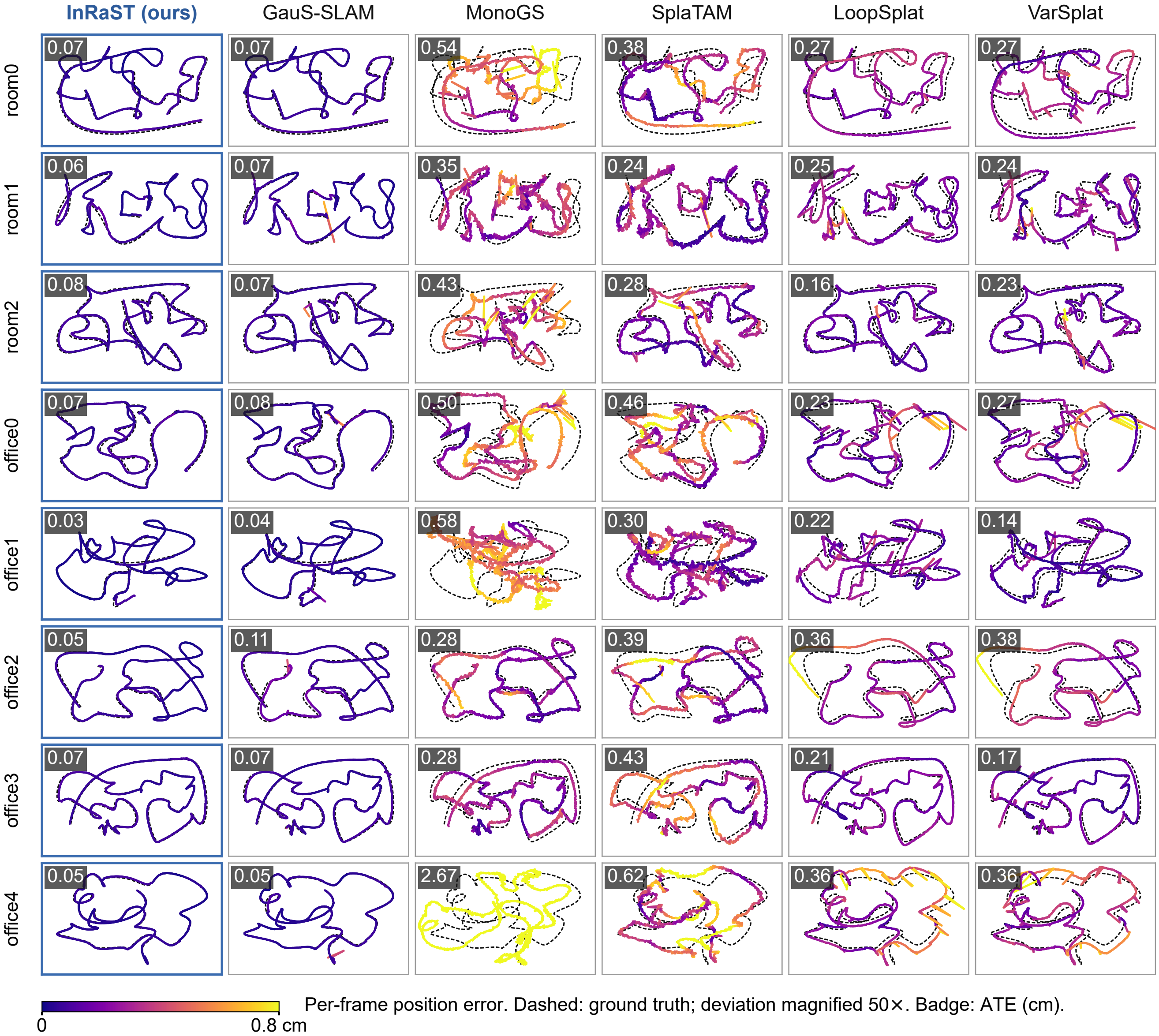

Figure 7. **Trajectories on all eight Replica test scenes**. Estimated camera path after SE(3) alignment, coloured by per-frame position error, against ground truth (dashed), projected on the main motion plane of the ground truth; the deviation is magnified $50\times$. Badges: ATE (cm). InRaST and GauS-SLAM stay on the ground truth in every scene; the 3D-Gaussian baselines drift visibly on several.

**The surfel tracker inside SLAM (dev).** With GauS-SLAM's back-end and schedule unchanged, P5 gave a Replica-HO4 mean ATE of 0.0473 cm against 0.0485 cm for the released system (ratio 0.976) with 0.145 instead of 0.587 s of tracking per frame: accuracy parity, not an improvement. On TUM-4 (fr1/xyz, fr1/rpy, fr1/desk2, fr3/structure_texture_far), P5 needed 45–55 LM iterations per frame and its mean ATE was 2.527 against 1.939 cm. Its fixed floors lay 57–377 times (depth) and 17–94 times (colour) below the TUM residual noise, so the IRLS weights concentrated on few pixels (effective sample frac-tion 5–17 % against 88–89 % on Replica) and convergence was linear. MAD-scaled floors and the colour offset (setting N3, chosen among three mechanism-driven variants by a pre-registered rule) gave 1.932 against 1.939 cm (ratio 0.996) with 0.350 instead of 1.163 s of tracking per frame, and on two Replica-HO4 scenes 0.0283 against 0.0287 cm: again parity. On TUM, 69–83 % of N3's level solves still end after 8 rejected trials at the noise-level optimum, which costs renders without moving the pose.

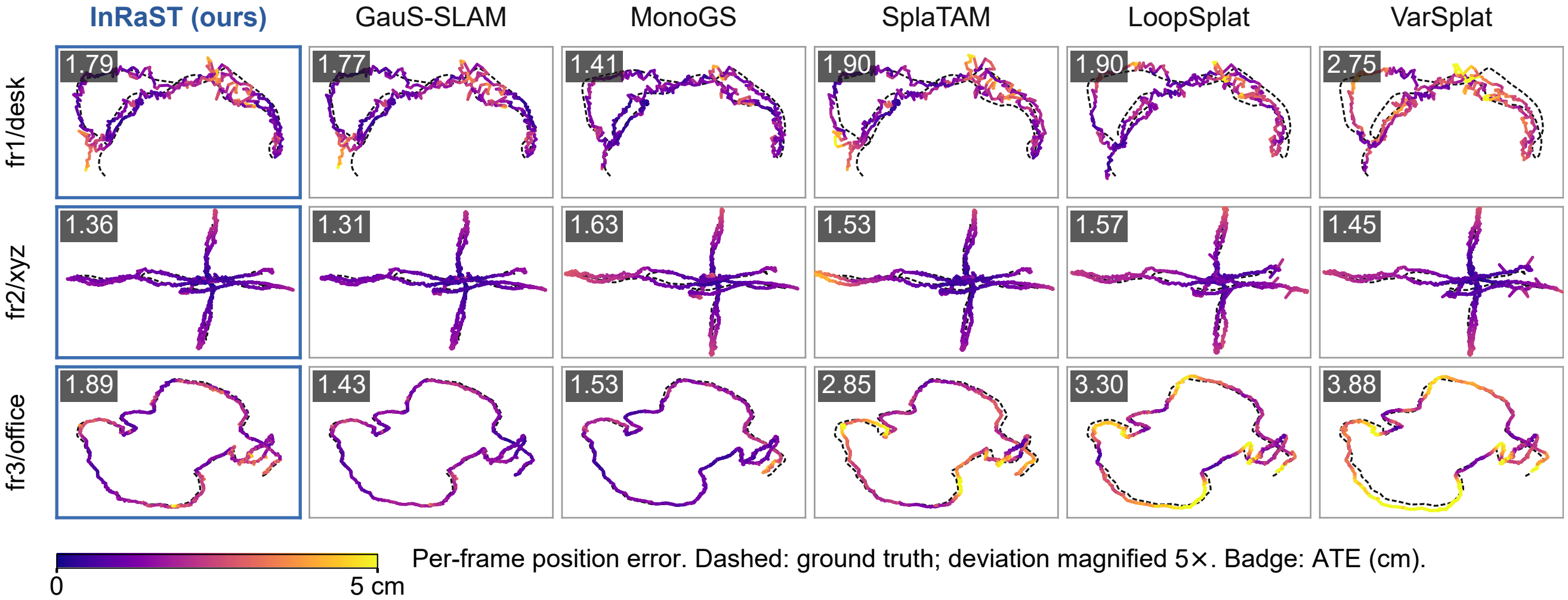

Figure 8. **Trajectories on the three TUM RGB-D test sequences**, as in Fig. 7 with the deviation magnified $5\times$.

## B.1. Frame-time breakdown

Table 4 of the main paper gives the frontend breakdown for back-to-back pairs of the released schedule and T1+T2 with the frozen tracker. Because queued steps no longer sleep, the back-end also runs more map iterations in the same sequences (6921 to 10216 on Replica-HO4, 5432 to 7144 on TUM-2); the remaining frontend time (other) stays at 0.02–0.03 s per frame.

# C. The 3D-Gaussian instantiation

**Residuals and weights.** At pyramid level $s$ the colour residuals are $r_c = \mathcal{P}_s[e^a \hat{C}_c + b - I_c]$ and the depth residual is $r_d = \mathcal{P}_s[\hat{D} - D]$, with $\mathcal{P}_s$ the $s \times s$ area average. The weights are $w_c = \frac{\lambda_{\mathrm{rgb}}}{3|\mathcal{M}_c|} m_c\, o$ and $w_d = \frac{1-\lambda_{\mathrm{rgb}}}{|\mathcal{M}_d|} m_d\, o$, with $\lambda_{\mathrm{rgb}}$ the MonoGS colour/depth balance, $m_c$ the MonoGS RGB-boundary mask on the pooled image, $m_d$ the indicator that every pixel of the block has valid depth ($D > 0.01$ m), $|\mathcal{M}_{\cdot}|$ the number of active pooled pixels, and $o$ the indicator that the minimum rendered opacity in the block exceeds 0.95. The cost is $\sum_q (\sum_c w_c \rho_\delta(r_c) + w_d \rho_\delta(r_d)) + k_a(a - a_0)^2 + k_b(b - b_0)^2$ with $\rho_\delta$ twice the Huber function, $\delta = 0.05$, $k_a = k_b = 0.01$ and $(a_0, b_0)$ the previous frame's exposure; IRLS weights are $w \min(1, \delta/|r|)$. The constant-velocity prediction is used only if the last 5 frames were healthy and its velocity is at most $15^\circ$ and 15 cm per frame. The guard thresholds were derived from development statistics (largest inter-frame motion $9.1^\circ$ / 6.14 cm; smallest healthy coverage ratio 0.535).

**Selection.** On each sequence of the third fresh set (five TUM RGB-D, three non-test Replica scenes with trajectories generated from templates, two ETH3D SLAM sequences) the reference configuration (the same tracker with previous-pose start and no guard) and every candidate ran twice; sequences were classified as normal (reference mean ATE $\leq 5$ cm) or failure. A candidate passed if (a) its pooled ATE on the normal sequences did not exceed the reference's by more than $\max(0.05\,\mathrm{cm}, 2\,\mathrm{SE})$, (b) its PSNR was not lower by more than 0.3 dB on any normal sequence, (c) on every failure sequence its ATE stayed within $2\,\mathrm{sd}\sqrt{1 + 1/n}$ of the reference, and (d) it lost tracking on no normal sequence. The constant-velocity-plus-guard configuration passed (pooled normal ATE 1.543 vs 1.651 cm, threshold 0.224 cm); a multi-process check with the same rule passed before any multi-process test result was inspected.

**Design choices.** On the second fresh set (normal sequences only), removing exposure from the tracker (6-DoF, exposure fixed at identity) raised the ATE of the one normal TUM sequence from 3.49 to 16.31 cm (PSNR $-2.16$ dB) and made no measurable difference on the synthetic sets; a separate closed-form exposure fit followed by a 6-DoF solve was not measurably different from the joint solve. Replacing the centre-only Jacobian by the observed-image-gradient Jacobian of VIGS-Fusion was measurably worse on the two normal Replica sequences ($+0.40$ cm) and not measurably different on ICL-NUIM and TUM; its gradient agrees less well with the true cost gradient (cosine 0.9964 and 0.9001 at initial and converged poses).

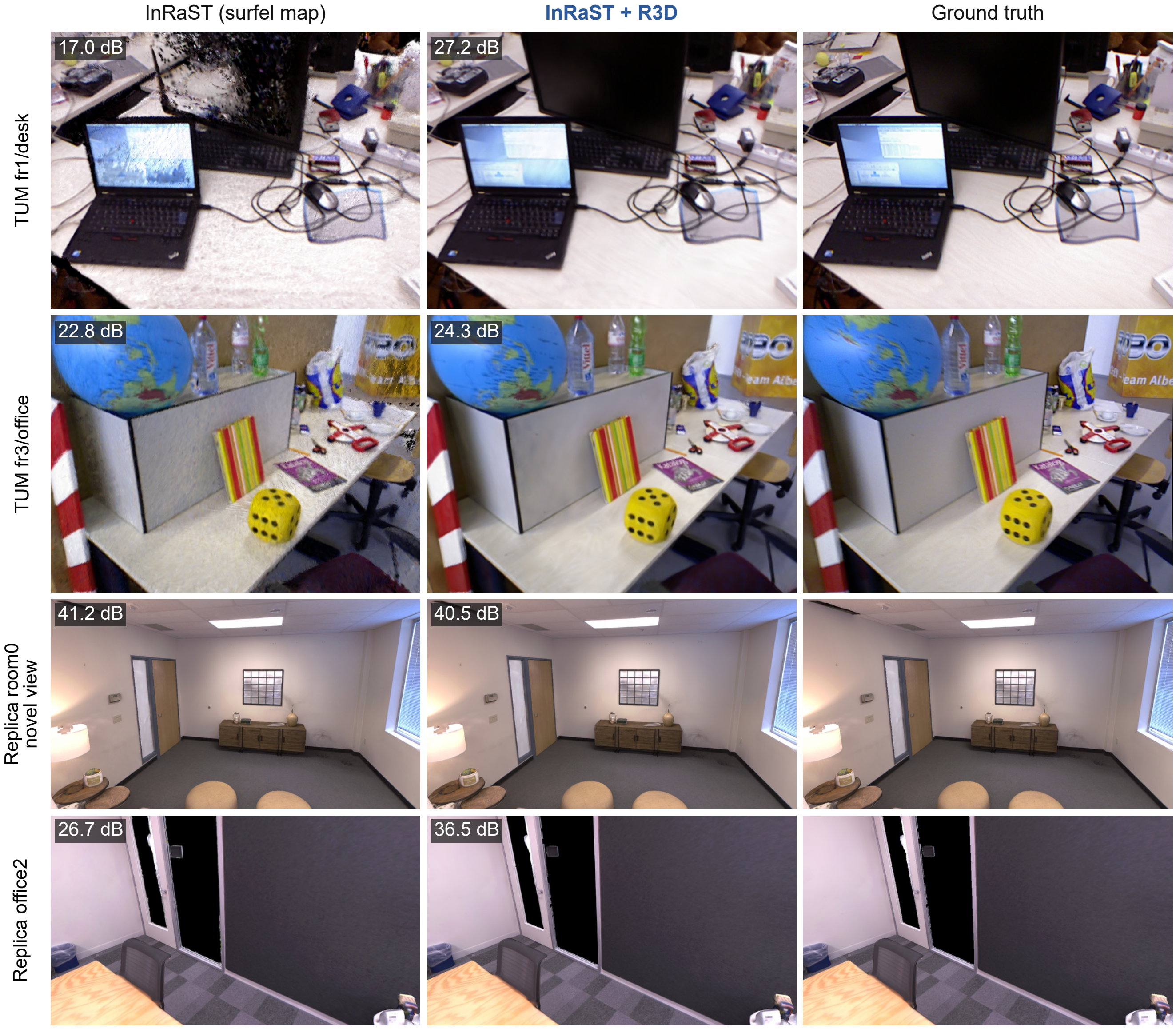

Figure 9. **Effect of the appearance layer (R3D).** Renders of the InRaST surfel map, of InRaST + R3D and the ground truth, with PSNR (dB). The layer removes the surfel artefacts on real TUM RGB-D images (fr1/desk: $17.0 \rightarrow 27.2$ dB) and on the dark wall of Replica office2 ($26.7 \rightarrow 36.5$ dB); depth and geometry remain those of the surfel map.

Table 11. Test set per sequence, InRaST-3DGS (3 runs per sequence and mode; ATE in cm; FPS = MonoGS-reported SLAM FPS, the window used for MonoGS in Table 1).

| | Replica-8 | | | | | | | | | TUM-3 | | | |
|---|---|---|---|---|---|---|---|---|---|---|---|---|---|
| | room0 | room1 | room2 | office0 | office1 | office2 | office3 | office4 | mean | fr1/desk | fr2/xyz | fr3/office | mean |
| InRaST-3DGS SP ATE | 0.350 | 0.165 | 0.213 | 0.332 | 0.173 | 0.250 | 0.127 | 0.691 | 0.288 | 1.463 | 1.377 | 1.958 | 1.600 |
| run-to-run SD | 0.144 | 0.013 | 0.010 | 0.018 | 0.009 | 0.012 | 0.007 | 0.033 | – | 0.044 | 0.032 | 0.147 | – |
| InRaST-3DGS SP FPS | 1.36 | 1.69 | 1.32 | 1.66 | 2.19 | 1.27 | 1.27 | 1.45 | 1.53 | 2.79 | 10.84 | 4.48 | 6.04 |
| InRaST-3DGS MP ATE | 0.480 | 0.327 | 0.384 | 0.375 | 0.188 | 0.272 | 0.234 | 1.380 | 0.455 | 1.418 | 1.864 | 2.026 | 1.770 |
| run-to-run SD | 0.043 | 0.052 | 0.010 | 0.037 | 0.013 | 0.027 | 0.029 | 0.034 | – | 0.036 | 0.207 | 0.628 | – |
| InRaST-3DGS MP FPS | 3.45 | 3.87 | 3.49 | 3.72 | 4.07 | 3.38 | 3.40 | 3.44 | 3.60 | 3.80 | 5.89 | 4.43 | 4.71 |

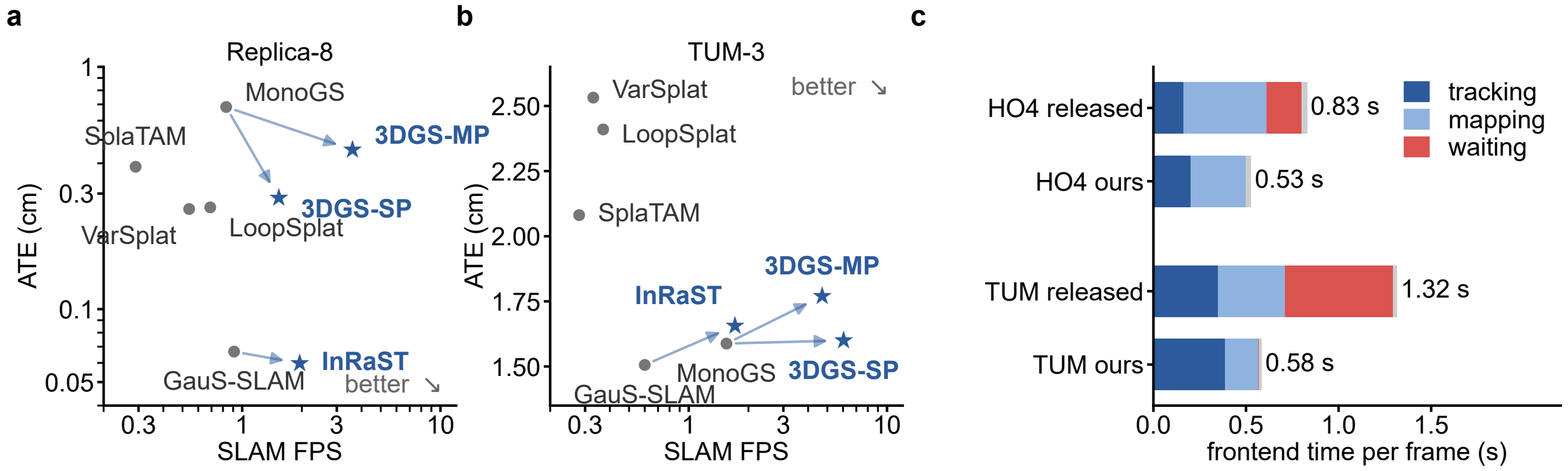

Figure 10. **Where the speed-up comes from.** (a, b) Test-set ATE against SLAM FPS; arrows connect each host to the system we build on it (2DGS-SLAM, 11–18 cm, is outside the plotted range). (c) Frontend time per frame with the released schedule and with T1+T2 (development data, Table 4): the wait for the back-end disappears.

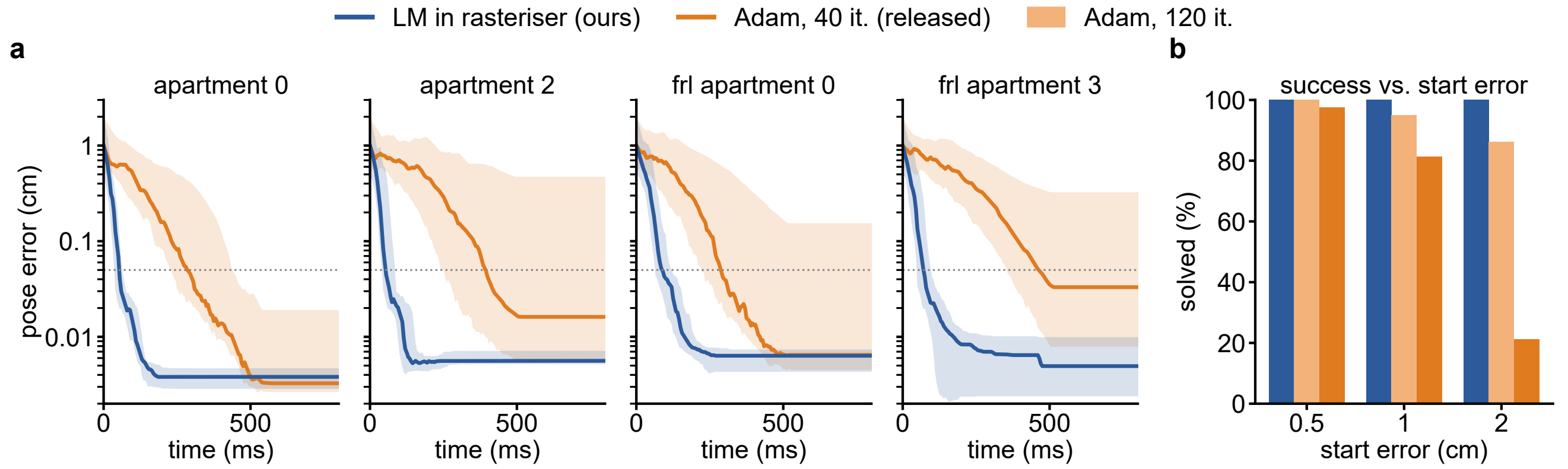

Figure 11. **Fixed-map convergence per development scene.** (a) Median pose error over time (bands: interquartile range) for the 60 solves of each Replica-HO4 scene; dotted: 0.05 cm. (b) Fraction of solves below 0.05 cm and $0.05^\circ$ by start error. The LM tracker solves all 240 problems at every start size; the released 40-iteration Adam tracker solves 97.5, 81 and 21 % from 0.5, 1 and 2 cm.

**Pose–map feedback.** On the four Replica-HO4 scenes, building the map of the 3D-Gaussian system at ground-truth keyframe poses that are frozen in the mapping objective, while the tracker still estimates every frame against that map, reduces the mean ATE from 0.330 to 0.043 cm (Table 12); the error along the optical axis vanishes (camera-frame $z$ bias $-0.636$ against $-0.003$ mm). Seeding new Gaussians at ground truth alone recovers a share of 0.238 of this effect. The tracked keyframe insertion error of the reference grows from 0.16–0.18 cm in the first 400 frames to 0.66–0.68 cm in the last 400.

Table 12. Pose–map feedback on the 3D-Gaussian system (dev; ATE in cm; reference = mean of two runs). Share = (reference − arm)/(reference − ORA).

| Arm | apt_0 | apt_2 | frl_0 | frl_3 | mean | share |
|---|---|---|---|---|---|---|
| reference (tracked mapping poses) | 0.7628 | 0.1259 | 0.2167 | 0.2137 | 0.3298 | 0 |
| ORA (GT mapping poses, frozen) | 0.0706 | 0.0324 | 0.0342 | 0.0302 | 0.0418 | 1 |
| D3 (ORA, seeding at tracked pose) | 0.0743 | 0.0317 | 0.0335 | 0.0314 | 0.0427 | 0.997 |
| D1 (seeding at GT only) | 0.5373 | 0.1290 | 0.1915 | 0.1872 | 0.2613 | 0.238 |
| D2 (mapping poses frozen at tracked) | 0.4063 | 0.3359 | 0.6915 | 0.4452 | 0.4697 | −0.486 |

**Surfels and 3D Gaussians inside GauS-SLAM.** By a single-factor ablation (released GauS-SLAM with one ingredient removed by its authors' switches; four Replica-HO4 scenes; gap to the 3D-Gaussian system 0.290 cm), removing the opacity normalisation of the rendered depth reproduces a share of 0.581 of the gap (mean ATE 0.2171 cm) and replacing the 2D surfels by isotropic 3D Gaussians 0.286 (0.1314 cm); the other ingredients tested stay below 0.25.

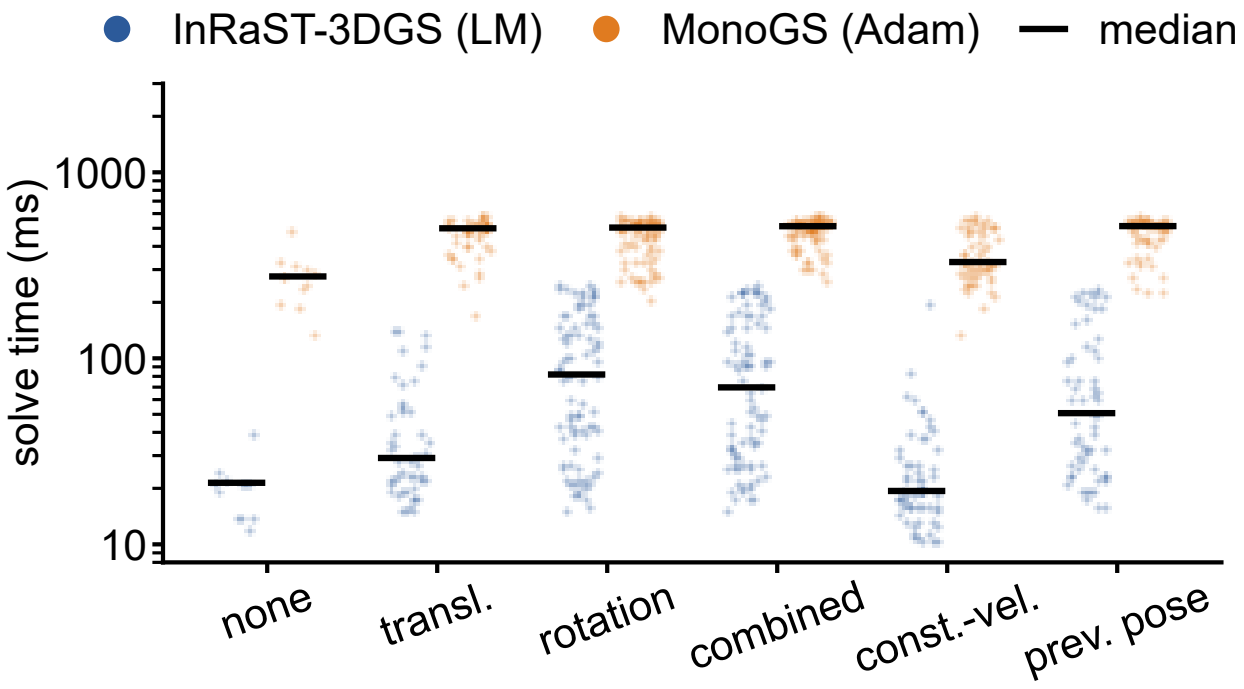

Figure 12. **3D-Gaussian tracker: solve time by start type** on 348 fixed-map problems (Replica-HO4 and ICL-NUIM development maps; one GH200). Each dot is one solve; bars: medians. The LM tracker needs 19–82 ms (median) against 276–514 ms for MonoGS's Adam tracker.

Table 13. Appearance stages on the test set, Replica-8 per scene (novel-view PSNR in dB, mean of 3 runs). P: InRaST's own final refinement; R4: a simpler stage-R variant without view-dependent colour and background layer; R: stage R as reported; Fill: surfels in its background layer; R3D: stage R3D.

| Scene | P | R4 | R | R − P | Fill | R3D | R3D − P |
|---|---|---|---|---|---|---|---|
| room0 | 36.80 | 36.85 | 36.86 | +0.06 | 13 | 36.27 | −0.53 |
| room1 | 35.73 | 35.90 | 35.90 | +0.18 | 17 | 35.80 | +0.07 |
| room2 | 38.64 | 38.51 | 38.45 | −0.19 | 34 | 38.92 | +0.28 |
| office0 | 43.00 | 42.53 | 42.63 | −0.37 | 202 | 43.79 | +0.79 |
| office1 | 42.51 | 41.48 | 41.41 | −1.10 | 44 | 43.09 | +0.58 |
| office2 | 37.52 | 37.21 | 37.01 | −0.51 | 5242 | 36.68 | −0.83 |
| office3 | 38.39 | 38.45 | 36.88 | −1.50 | 7604 | 37.25 | −1.14 |
| office4 | 39.05 | 38.86 | 38.79 | −0.26 | 21 | 38.77 | −0.28 |
| mean | 38.95 | 38.72 | 38.49 | −0.46 | – | 38.82 | −0.13 |

## D. Stage R: selection and test details

**Development.** Variants were screened on four TUM development sequences and two Replica-HO4 scenes with every fifth frame held out of the refinement (a novel-view guard on views the SLAM had used). A variant was eligible if its Replica guard PSNR was at most 0.10 dB below the re-implemented default refinement, its TUM depth L1 at most 1.05 times, and its refinement time at most half the SLAM time on every sequence; the reported variant was selected under these criteria with a TUM PSNR margin of at least 0.30 dB over the simpler variant R4.

**Held-out selection.** On a fresh set (four TUM RGB-D, two ETH3D and two non-test Replica sequences; SLAM trajectories sealed unread) the reported variant raised the mean PSNR of the six real sequences from 17.24 (R4) to 18.34 dB ($+0.01$ to $+2.89$ dB per sequence) and changed the Replica novel-view PSNR by $+0.08$ dB, and was adopted.

Table 14. TUM-3 SSIM and LPIPS for every TUM row of Table 3 (test set, every fifth frame, each system's own image model as for P1). Mean ± SD over three runs where given. Map, [b], [c] and [r] as in Table 3.

| System | Map | SSIM ↑ | LPIPS ↓ |
|---|---|---|---|
| **InRaST** | E | 0.670 ± 0.001 | 0.334 ± 0.002 |
| **InRaST** | P | 0.684 ± 0.002 | 0.322 ± <0.001 |
| **InRaST + R** | R | 0.723 ± 0.004 | 0.263 ± 0.003 |
| **InRaST + R3D** | R3D | 0.850 ± 0.001 | 0.151 ± <0.001 |
| InRaST-3DGS, SP | E | 0.732 | 0.330 |
| InRaST-3DGS, SP | P | 0.820 | 0.233 |
| InRaST-3DGS, MP | E | 0.728 | 0.337 |
| InRaST-3DGS, MP | P | 0.819 | 0.238 |
| InRaST-3DGS ref., MP[r] | P | 0.826 | 0.217 |
| GauS-SLAM [39] | E | 0.656 | 0.346 |
| GauS-SLAM [39] | P | 0.690 ± 0.003 | 0.315 ± 0.003 |
| 2DGS-SLAM [47][c] | E | 0.525 | 0.555 |
| MonoGS [29][b] | P | 0.825 ± 0.001 | 0.224 ± 0.001 |
| SplaTAM [21] | E | 0.768 | 0.263 |
| LoopSplat [49] | E | 0.821 | 0.189 |
| LoopSplat [49] | P | 0.774 | 0.256 |
| VarSplat [40] | E | 0.826 | 0.185 |
| VarSplat [40] | P | 0.772 | 0.258 |

**Test.** Table 13 lists the Replica scenes. On TUM-3 (own image model over all pixels / P2, dB) it gives 20.37 / 20.52 on fr1/desk, 24.24 / 24.25 on fr2/xyz and 22.02 / 22.49 on fr3/office. With the learned per-frame appearance applied the TUM-3 values would be 24.08 / 24.41 dB. A per-frame least-squares affine colour fit on the scored pixels, applied identically to every system, raises InRaST + R to 24.53 dB and VarSplat to 24.17 dB in P2: most of our TUM deficit is a global per-frame colour mismatch between a map with one appearance and frames whose exposure drifts.

## E. Implementation details

**Runaway guard.** The tracker retracks from the previous pose if the result is not finite, moves by more than 15 cm or $15^\circ$ from the previous frame, or its coverage (fraction of pixels with non-zero weight at the finest level) falls below $\max(0.05,\ 0.4\times$ the median of the last 30 healthy frames$)$. A ridge of $10^{-12}\mathbf{I}$ is added to the damped system.

**Code integration.** Each tracker adds one CUDA entry point to the host's rasteriser; released files only receive additions, and a configuration key selects the tracker. The sur-fel kernel runs in single precision with centred depth moments; mixed- and double-precision builds exist for verification (Appendix B).

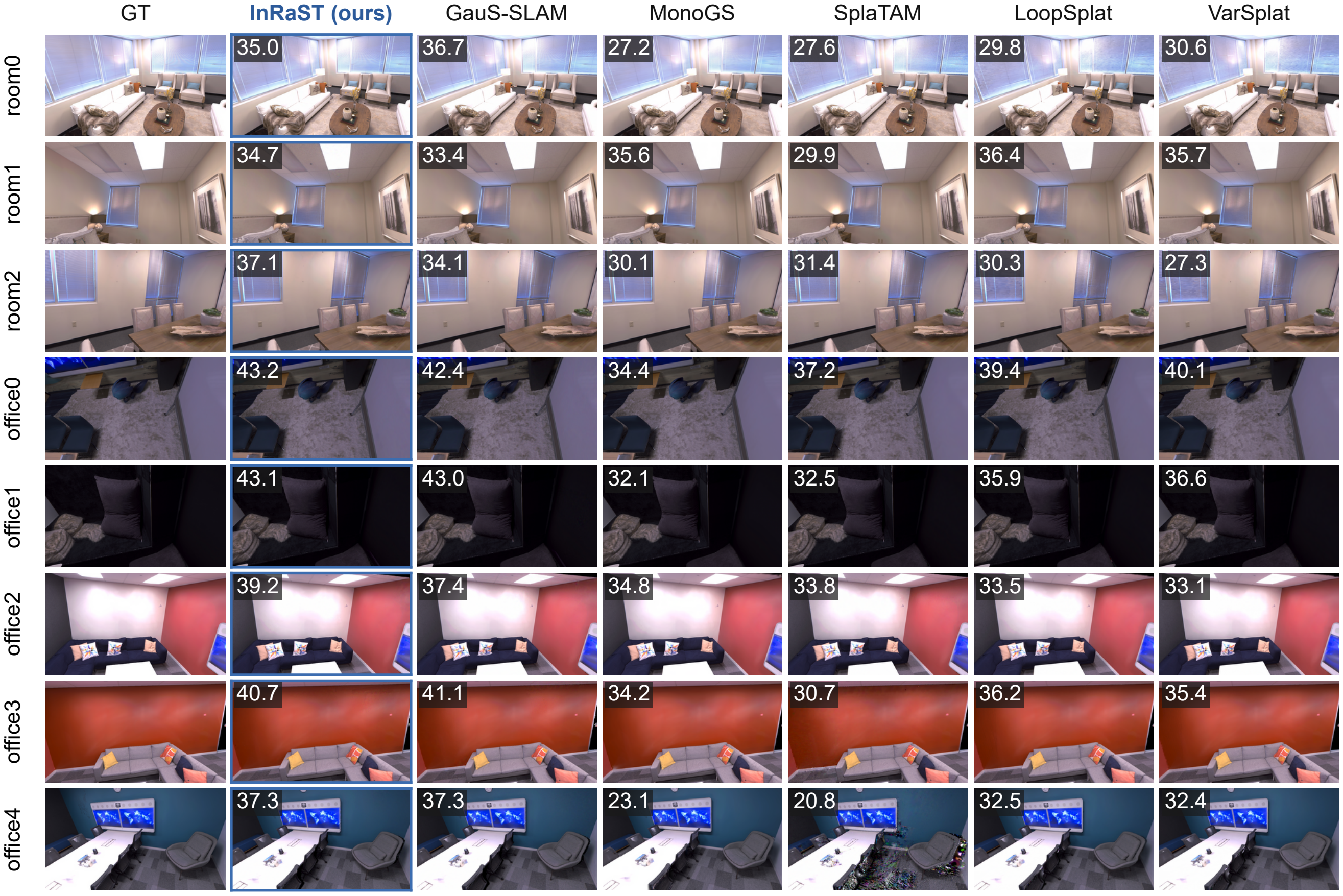

Figure 13. **Novel-view renders on all eight Replica test scenes** (novel view 100 of each scene; same map per system as in Table 3). Badges: PSNR (dB) of this view over observed pixels. InRaST keeps the rendering quality of GauS-SLAM; MonoGS and SplaTAM degrade most on office4.

# F. Optional appearance stages

## F.1. Method

Both stages run after SLAM at the fixed SLAM poses and leave the trajectory unchanged.

**Stage R.** In place of GauS-SLAM's default final refinement, stage R refines the end-of-SLAM surfel map at the fixed SLAM poses with three times the default number of Adam iterations, a colour $L_1$ term over all covered pixels (rendered opacity $> 0.5$) in addition to the depth-valid ones, first-order spherical-harmonic colour and a per-training-frame affine appearance $e^{a_c} I + b_c$ inside the loss. Holes without sensor depth are filled by appearance-only surfels at a fallback depth that do not enter depth or geometry. We report it as InRaST + R.

**Stage R3D.** Every end-of-SLAM surfel becomes one 3D Gaussian with the same centre, opacity, rotation, in-plane scales and colour and a third scale of $0.1$ times the smaller in-plane scale along the normal. All parameters of this layer are optimised by MonoGS's colour refinement [29] with its 3DGS rasteriser at the fixed SLAM poses: 26,000 iterations, one training frame per iteration, loss $0.8\,L_1 + 0.2\,(1 - \mathrm{SSIM})$, MonoGS's learning rates, no densification, pruning or exposure. Colour is rendered from the layer; depth, opacity, TSDF fusion and meshes come from the unchanged surfels, so the geometry of InRaST + R3D is that of the end-of-SLAM map and its ATE is that of InRaST. The layer moves away from the surfels (median about 4 cm on development data) and is used only for appearance; refining colours alone (variant R3D-a below) does not reproduce the surfel image.

## F.2. Stage R3D: selection and test details

**Rule and variants.** The conversion, the refinement schedule and the rules below were frozen before any R3D refinement of more than 300 iterations. Two variants were pre-registered: R3D-a refines only the colours of the converted layer, R3D-b all its parameters. On development data (four TUM sequences, set S; two Replica-HO4 scenes with every fifth frame held out), a variant passed if its TUM mean PSNR was at least 0.30 dB above stage R (20.765 dB), its Replica held-out PSNR at most 0.10 dB below the re-implemented default refinement (40.607 dB), and its refinement time at most the SLAM time on every map.

**Development.** R3D-a failed (TUM 18.002 dB, Replica 38.276 dB). R3D-b passed (TUM 23.463 dB, stage R 20.465 dB; Replica 42.370 dB; at most 0.53 times the SLAM time) and was selected. Refining colour alone fails because the conversion does not reproduce the surfel image: before the freeze, renders of a converted map agreed with the surfel renders of the same map to only 20–37 dB on TUM and 35–47 dB on Replica, and R3D-a ends 2.46 dB below stage R on TUM. On non-training frames of set S, R3D-b's PSNR is close to its training-frame PSNR (e.g. 22.53 against 23.80 dB on fr1/desk2).

**Layer drift.** The layer leaves the surfels: on the TUM development maps 96–97 % of the Gaussians move by more than 1 cm (median 4.1–4.5 cm, 99th percentile 14–15 cm), 26–36 % change a scale by more than a factor of two, and the mean opacity falls from 0.54–0.59 to 0.41–0.51; on Replica the median displacement is 3.8–4.1 cm. None of this reaches the geometry outputs, which come from the unchanged surfels.

**Held-out selection.** The fresh set has 11 sequences: six Replica trajectories generated with new seeds in the six non-test, non-development scenes (the scenes of the stage-R set), two TUM RGB-D sequences (fr2/rpy, which shares the scene of the test sequence fr2/xyz, and fr2/pioneer_360) and three ETH3D SLAM sequences (repetitive, cables_1, mannequin_head); a sixth real sequence was not available under the pre-registered coverage rule. SLAM trajectories were sealed unread. R3D-b was adopted iff its mean PSNR on the real sequences exceeded stage R's by at least 0.30 dB and its mean Replica novel-view PSNR was at most 0.10 dB below stage R's: real 23.902 against 20.753 dB ($+3.15$; $+1.20$ to $+4.49$ per sequence), Replica 39.418 against 39.226 dB ($+0.19$; $-1.20$ to $+1.16$ per sequence). Because geometry is that of the end-of-SLAM map, depth L1 there is worse than stage R's on several sequences (e.g. fr2/pioneer_360 41.6 against 13.1 cm).

**Test.** R3D-b was applied once to the test maps (3 runs per sequence). On TUM-3 (own image model over all pixels / P2, dB) it gives 24.65 / 24.88 on fr1/desk, 26.21 / 26.22 on fr2/xyz and 25.62 / 26.07 on fr3/office; Table 13 lists the Replica scenes (novel-view change against InRaST (P) per run: $-0.20$, $-0.09$, $-0.10$ dB). On all 33 runs the depth L1 and hole fraction equal those of the end-of-SLAM map bitwise, so its Replica mesh metrics are those of the E map. A per-frame least-squares affine colour fit, applied identically to every system, raises InRaST + R3D to 26.39 dB in P2, VarSplat to 24.17 dB, the MonoGS-based reference configuration to 26.12 dB and upstream MonoGS to 26.30 dB. The R3D track used 7.23 GH200 GPU-hours, of which the test application used 4.20.

## G. Tracking variants for real sequences that did not pass

Each candidate in the first list was pre-registered with frozen rules, code checks and a readout script run once, and screened on eight real development sequences (seven TUM RGB-D, one ETH3D; two runs each) and two Replica-HO4 scenes. It had to lower the mean ATE ratio to InRaST on the real panel by at least 5 % (rule F1), lower the worst-1 % frame-to-frame error on at least two of three hard sequences (F2; loop closure used a drift-mechanism rule instead), stay within per-sequence guards (F3), not raise the Replica mean ratio by more than 5 % (F4) and keep at least 0.92 of the frame rate (F5). Ratios are $r = \mathrm{ATE}_{\mathrm{cand}}/\mathrm{ATE}_{InRaST} - 1$.

- *Gated Adam fallback*: the released 120-iteration Adam tracker on map-start and low-coverage frames (5–8 % of frames). $r = +0.155$ (SE 0.184), FPS $\times 0.91$; it helped fr2/dishes ($-11.9\,\%$) but lost one fr3/teddy run (195 cm). Failed F1, F3–F5.
- *Map handover, union*: up to 10 frames after a local-map switch tracked against the previous and the new local map. $r = +0.024$ (SE 0.075); it removed the fr3/teddy spikes (worst-1 % frame-to-frame error 27.7 to 7.0 cm) but worsened fr2/dishes (+33 %) and fr1/teddy (+32 %), as two slightly misaligned copies of the same surfaces are composited. Failed F1–F4.
- *Map handover, previous map only*: $r = +0.010$ (SE 0.048); spikes removed (6.3 cm), drift unchanged (fr3/teddy 49 cm); Replica $+0.20$. Failed F1, F2, F4.
- *Colour supervision without sensor depth*: the mapping colour loss also on covered pixels without sensor depth. $r = +0.072$ (SE 0.062); guards failed on fr1/room and fr3/teddy. Rendering PSNR rose by 2.0 dB on the panel. Failed F1, F3.
- *Motion prior*: a constant-velocity prior calibrated on ground-truth motion in every LM solve. Its information was $1.4 \times 10^{-6}$ of the data term at the finest level, so the candidate was expected to equal InRaST; the screening was cancelled before any output was read (no rule outcome).
- *Loop closure*: loop edges verified by coverage, correction bound, depth inliers and forward–backward consistency, and a pose graph. $r = -0.137$ (SE 0.101) on the panel ($-55\,\%$ and $-59\,\%$ on the two sequences with many revisits), but the Replica guard failed ($+0.49$; frl_apartment_0 0.26 to 0.60 mm) and the pre-registered drift-mechanism rule held on 0 of 5 sequences. Failed F4 and the mechanism rule.

Table 15. Test set per sequence, InRaST against its base GauS-SLAM (same runner, timing window and GPU type). ATE in cm, mean ± run-to-run SD over 3 runs. Relation per sequence: $2\sqrt{\mathrm{sd}^2_{\mathrm{ours}}/3 + \mathrm{sd}^2_{\mathrm{GauS}}/3}$. [‡]Set level: margin $1.25\times$ the bound under the pre-registered rule; not distinguishable under the SE variants (Sec. 4.2).

| | Replica-8 | | | | | | | | | TUM-3 | | | |
|---|---|---|---|---|---|---|---|---|---|---|---|---|---|
| | room0 | room1 | room2 | office0 | office1 | office2 | office3 | office4 | mean | fr1/desk | fr2/xyz | fr3/office | mean |
| **InRaST** ATE | 0.0694 | 0.0580 | 0.0678 | 0.0699 | 0.0350 | 0.0637 | 0.0611 | 0.0533 | **0.0598** | 1.817 | 1.321 | 1.829 | **1.656** |
| run-to-run SD | 0.0038 | 0.0046 | 0.0063 | 0.0039 | 0.0053 | 0.0137 | 0.0083 | 0.0052 | – | 0.028 | 0.031 | 0.111 | – |
| GauS-SLAM ATE | 0.0709 | 0.0838 | 0.0697 | 0.0781 | 0.0405 | 0.0781 | 0.0579 | 0.0557 | 0.0668 | 1.755 | 1.306 | 1.457 | 1.506 |
| run-to-run SD | 0.0024 | 0.0111 | 0.0084 | 0.0021 | 0.0026 | 0.0257 | 0.0142 | 0.0080 | – | 0.028 | 0.006 | 0.046 | – |
| relation | $\approx$ | $<$ | $\approx$ | $<$ | $\approx$ | $\approx$ | $\approx$ | $\approx$ | $<$[‡] | $>$ | $\approx$ | $>$ | $>$ |
| **InRaST** FPS | 1.95 | 1.83 | 1.88 | 2.07 | 2.39 | 1.81 | 1.75 | 1.89 | **1.95** | 1.62 | 1.89 | 1.63 | **1.71** |
| GauS-SLAM FPS | 0.96 | 0.89 | 0.87 | 0.95 | 0.99 | 0.83 | 0.83 | 0.96 | 0.91 | 0.64 | 0.51 | 0.66 | 0.60 |
| FPS ratio | 2.04 | 2.06 | 2.16 | 2.18 | 2.41 | 2.18 | 2.10 | 1.98 | 2.14 | 2.54 | 3.73 | 2.48 | 2.85 |

Table 16. Test set, InRaST per run: ATE (cm) and FPS of runs 1–3 (seeds 0–2).

| Sequence | ATE 1 | ATE 2 | ATE 3 | FPS 1 | FPS 2 | FPS 3 | frames |
|---|---|---|---|---|---|---|---|
| room0 | 0.0661 | 0.0687 | 0.0735 | 1.99 | 1.94 | 1.92 | 2000 |
| room1 | 0.0617 | 0.0528 | 0.0594 | 1.82 | 1.83 | 1.83 | 2000 |
| room2 | 0.0750 | 0.0652 | 0.0632 | 1.90 | 1.88 | 1.87 | 2000 |
| office0 | 0.0741 | 0.0665 | 0.0689 | 2.06 | 2.07 | 2.07 | 2000 |
| office1 | 0.0325 | 0.0314 | 0.0410 | 2.40 | 2.36 | 2.41 | 2000 |
| office2 | 0.0548 | 0.0569 | 0.0796 | 1.78 | 1.79 | 1.85 | 2000 |
| office3 | 0.0707 | 0.0564 | 0.0563 | 1.74 | 1.75 | 1.74 | 2000 |
| office4 | 0.0473 | 0.0557 | 0.0568 | 1.87 | 1.91 | 1.90 | 2000 |
| fr1_desk | 1.785 | 1.828 | 1.837 | 1.63 | 1.58 | 1.65 | 592 |
| fr2_xyz | 1.357 | 1.303 | 1.302 | 1.97 | 1.78 | 1.92 | 3397 |
| fr3_office | 1.885 | 1.702 | 1.901 | 1.67 | 1.54 | 1.68 | 2515 |

- *Loop closure with sensor-type constants*: the same with constants selected by a frame-0 sensor-noise estimate. On Replica no edge was accepted; the guard came out at $+0.081$ against $+0.05$, within the run-to-run noise (SE 0.096), and failed. It was forwarded to the held-out set by a disclosed decision outside the rule. There its mean ratio on six real sequences was $+0.099$ (mean $+2$SE $= +0.217$; rule $\leq -0.05$), and it was not adopted; the test set was not run.

**Diagnostics.** Two pre-registered diagnostics located the remaining gap on five of the real development sequences (L5, including fr1/room, fr1/teddy, fr2/dishes and fr3/teddy). The first replayed 630 frames from frozen frontend states of InRaST and solved each with the LM tracker, the released Adam tracker and single-ingredient variants. There is no open-loop solver gap: Adam's translation error is 0.514 mm higher (95 % CI $[-1.056, -0.001]$ for LM minus Adam) and the rotation error is equal. Dropping the MAD floors lowered the LM's open-loop translation error by 0.44 mm. At the solver's pose both objectives are lower than at the ground-truth-relative pose in 96–99 % of the real frames, by a median of about 20 %, and the objective rises monotonically towards that pose in about 90 % of them; on Replica there is no such bias. The second replayed the released frontend and InRaST's frontend with T1 or T2 switched off from the same keyframes. The replay reproduces the closed-loop within-map gap (7.27 against 5.95 mm; $+1.32$ mm, CI $[0.41, 2.25]$); switching T2 off makes it larger (7.75 mm), and T1 does not touch frontend tracking. The pre-registered reading that the map alone carries the gap does not hold (map effect $+0.59$ mm, CI $[-0.09, 1.10]$); a $2 \times 2$ map swap shows that each tracker is more accurate on the map built from its own poses (interaction $+2.09$ mm, CI $[0.82, 3.28]$). Neither diagnostic identified a candidate.

Table 17. Test set: difference of set-mean ATE, InRaST minus system (cm), and the bound $2\sqrt{\mathrm{SE}^2 + \mathrm{SE}_X^2}$ of the pre-registered rule.

| | Replica-8 | | TUM-3 | |
|---|---|---|---|---|
| System | $\Delta$ | bound | $\Delta$ | bound |
| GauS-SLAM | $-0.0071$ | 0.0057 | $+0.150$ | 0.050 |
| 2DGS-SLAM | $-17.659$ | 0.096 | $-9.446$ | 0.173 |
| MonoGS | $-0.623$ | 0.096 | $+0.068$ | 0.078 |
| SplaTAM | $-0.327$ | 0.0064 | $-0.425$ | 0.056 |
| LoopSplat | $-0.203$ | 0.0073 | $-0.755$ | 0.188 |
| VarSplat | $-0.199$ | 0.0084 | $-0.877$ | 0.223 |
| InRaST-3DGS SP | $-0.228$ | 0.022 | $+0.056$ | 0.075 |
| InRaST-3DGS MP | $-0.395$ | 0.014 | $-0.114$ | 0.259 |

**Anchoring to the constant-velocity prediction.** Two further candidates added a translation term pulling the LM solution towards the constant-velocity prediction on real data (switched on by the frame-0 sensor-noise estimate; Replica runs the unchanged tracker). They were screened in closed-loop replay on the segments of the second diagnostic (Stage A: closure of at least half of the 1.324 mm gap, paired CI above zero, Replica within the replay floor, rotation guard, tracking time at most 1.05 times), then in full development SLAM (Stage B: L5 geometric-mean ATE ratio at most 0.95, three further real sequences, guards, Replica, frame rate), then on a fresh set (Stage C).

- *Quadratic damping* with weight 0.05 or 0.20 of the data information, plus an arm with iteration caps divided by three. No arm passed Stage A: weight 0.05 closed 0.673 mm on the point estimate but its CI was $[-1.56, +2.30]$ (it helped the slow, smooth sequences and hurt the fast fr1/room); weight 0.20 was worse on average; the reduced caps were worse (CI $[-1.65, -0.34]$) and failed the rotation guard.
- *Cauchy (robust) anchor* with weight 0.05 or 0.10 and two scales. The arm with weight 0.05 and scale 12.28 mm passed every accuracy part of Stage A (closure 0.93, $+1.229$ mm, CI $[0.069, 2.434]$) but failed the time cap (1.081 times, from 15 % more LM iterations). Before Stage B, the time cap was replaced by an end-to-end rule (development SLAM FPS at least 0.90 of InRaST's), and the arm was forwarded to Stage B. Stage B failed: L5 geometric-mean ATE ratio 1.335, and on the three further sequences the ATE grew from 3.83 to 43.0 cm (fr1/desk2) and from 0.93 to 13.9 cm (ETH3D planar_2); four sequences failed the guards, while Replica and frame rate (0.987) passed. Its frame-to-frame error within local maps was 0.28–0.41 of InRaST's on three smooth sequences, but the ATE did not follow.

**Objective, solver and back-end in closed loop.** A pre-registered factorial on fr2/dishes and fr3/teddy, the two development sequences that carry most of the closed-loop gap (two or three runs per cell), crossed the objective (ours or GauS-SLAM's) with the solver (LM or the released 120-iteration Adam loop) inside our pipeline and added the released system. Our gap to the released system is real on both sequences (log ATE $+0.33$ and $+0.64$; every run of ours above every released run) and follows the solver: Adam lowers the ATE under both objectives (pooled log-ATE contrasts $-0.73$ and $-0.85$, CIs excluding 0), GauS-SLAM's objective raises it (pooled $+0.34$), and the back-end schedule has no effect ($-0.02$, CI $[-0.08, 0.06]$). The released Adam loop inside our pipeline matches the released system (18.6 against 18.2 cm; 21.3 against 22.8 cm) at 1.5 times its frame rate, but at 0.45–0.58 of ours. The objective-swap candidate failed both its ATE and its frame-rate term (geometric-mean ratios 1.413 and 0.871). Analysis of these runs found that LM's per-frame error is higher both in the bulk (median 1.31–1.57 times Adam's) and in a heavy tail (the worst 1 % of frames carry 69–96 % of the mean-square excess), concentrated on low-coverage frames and guard retracks. LM's steps are not larger than Adam's, and nearly all of its cost decrease happens at the coarsest pyramid level.

**Adam-based and hybrid trackers.** Six further pre-registered studies tried to keep Adam's closed-loop accuracy at our frame rate. All ran behind the frame-0 sensor gate (Replica runs the unchanged tracker), had to keep at least 0.93 of our frame rate on fr2/dishes and fr3/teddy (gate F), and were then screened with four runs per sequence: the first study on the five real development sequences and three further sequences (fr1/desk2, fr3/structure_texture_far, ETH3D planar_2), the later ones first on planar_2 and fr1/desk2, where the first study had failed.

- *LM on the coarse levels followed by 10 or 20 Adam steps, or 40 Adam steps alone.* All three passed gate F; none passed all screens. Adam alone lowered the geometric-mean ATE ratio on the five sequences to 0.717 (CI $[0.457, 0.957]$; fr3/teddy 14.1 against 47.4 cm) at our frame rate (1.001), but failed on planar_2 on every run (3.76 against 0.87 cm); the two hybrids missed the five-sequence rule (1.087 and 0.963). Before any result of this stage was read, its design was amended to isolated runs, one per GPU, because packed runs (four per GPU) tracked 4–5.4 times slower per frame than isolated ones instead of the projected 2.3 times, and packing changes the timing-dependent interleaving of tracking and mapping. Analysis of these runs traced the planar_2 failure to under-correction on a weakly constrained scene (median progress 0.27 of the required correction), not to the step budget, and found budget-limited frames only on the fast hand-held fr1 sequences.
- *Gauss–Newton finish at full resolution, or the released learning rates held over 40 Adam steps*, and *both combined* with two iteration caps. All four arms passed gate F (0.948–1.064) and failed the early screen on planar_2 (1.07–2.48 against a limit of 0.97 cm); holding the learning rates fixed fr1/desk2 (1.03–1.08 times ours).
- *An additional LM finish at a coarse level*, a *guarded coarse level* and an *observability-gated coarse level*. All four arms failed gate F (at most 0.903); the first two arms also crashed with a singular matrix in their first attempts, counted as a failure.
- *The observability gate read from the first LM iteration.* It passed gate F (1.087) but failed the early screen on planar_2 (1.18 against 0.97 cm) and fr1/desk2 (4.20 against 4.06 cm).

**Open-loop diagnosis of the objective.** A pre-registered study of 495 replayed frames tested three explanations of the per-frame error on real data: the construction of the pooled pyramid, the handling of the validity mask and the damping carried between levels. None was identified: the largest gain on the five sequences was 3.5 % against the required 30 %, and every confidence interval contained zero. Started at the ground-truth-relative pose, LM on the full-resolution objective moves at least 4.2 mm away on the five sequences (planar_2 1.2, fr1/desk2 4.6, Replica-HO4 0.017 mm; 83 % of these solves were still moving at their cap, so 4.2 mm is a lower bound). The 8$\times$ pooled level moves the pose away from the constant-velocity start (7.58 to 7.84 mm), and the finer levels bring it back to 7.11 mm.

Table 18. Development runs by tracker and back-end (ATE in cm; FPS = mean over the four scenes on one GH200). Run sources: (1) released GauS-SLAM, seed 0; (2a) apartment_2 and frl_apartment_0 from the confirmation of the frozen tracker, apartment_0 and frl_apartment_3 from separate reference runs; (2b) and (3) the two arms of the back-to-back pairs of Table 4. [e]Two of the four values are given to two decimals in the source. ($3'$) a second run of the same configuration from a later paired development study. TUM-2: mean of fr1/desk2 and fr3/structure_texture_far. –: not run.

| | | | Replica-HO4 | | | | | | TUM | |
| --- | --- | --- | --- | --- | --- | --- | --- | --- | --- | --- |
| Configuration | Tracker | Back-end | apt_0 | apt_2 | frl_0 | frl_3 | mean | FPS | TUM-4 | TUM-2 |
| (1) GauS-SLAM (released) | Adam | GauS-SLAM, released schedule | 0.0755 | 0.0228 | 0.0345 | 0.0611 | 0.0485 | 0.92 | 1.939 | 2.315 |
| (2a) tracker only, run a | LM (N3) | GauS-SLAM, released schedule | 0.0958 | 0.0284 | 0.0282 | 0.0638 | 0.0541 | 1.12[e] | 1.932 | 2.299 |
| (2b) tracker only, run b | LM (N3) | GauS-SLAM, released schedule | 0.0978 | 0.0451 | 0.0323 | 0.0593 | 0.0586 | 1.11 | – | 2.423 |
| (3) InRaST | LM (N3) | GauS-SLAM, T1 + T2 | 0.0529 | 0.0408 | 0.0339 | 0.0625 | 0.0475 | 1.87 | – | 2.466 |
| ($3'$) InRaST, second run | LM (N3) | GauS-SLAM, T1 + T2 | 0.0667 | 0.0449 | 0.0336 | 0.0517 | 0.0492 | 1.87 | 1.888 | 2.208 |

**RGB–depth timing and rolling shutter.** Two further pre-registered open-loop diagnostics tested sensor-timing explanations on the same probes. In the loader's association, colour and depth of the fr1 and fr2 development sequences are offset by a median of 7–10 ms (90th percentile about 16 ms), whereas fr3 is effectively synchronised (median 0.02 ms) and ETH3D exactly so; the displacement predicted from this offset does not track the per-frame error (Spearman 0.08, 95 % CI $[-0.15, 0.39]$ over 362 probes, against a pre-registered threshold of 0.30), so the study stopped before its GPU stage. A linearised rolling-shutter correction of the residual (row-time pose, first order in the per-pixel Jacobian; a readout of $+15$ ms selected on one half of the probes of the five sequences and judged on the other; six local maps per sequence under the pre-registered cap, and the constant-velocity arm evaluated only on the judging half and fr1/desk2) raised the per-frame error on the five sequences (10.24 against 7.48 mm with ground-truth velocity, 11.66 mm with the constant-velocity estimate) and on fr1/desk2 (24.7 against 8.4 mm with the constant-velocity estimate); at the fr1 and fr2 rotation rates the first-order model is inaccurate. On the slow fr3/nostructure_texture_near_withloop (median rotation rate 0.26 rad/s), the correction with ground-truth velocity lowered the error on both halves (6.85 to 5.54 mm on the judging half). A third diagnostic replaced the first-order correction by exact row-band rendering: 30 bands of 16 rows, each rendered with the full camera at its row-time pose and identical to the tracker at zero readout time. With the readout ($+15$ ms, colour only) selected on one half, the per-frame error on the judging half of the five sequences was 7.70 mm with ground-truth velocity and 8.81 mm with the constant-velocity estimate, against 6.83 mm uncorrected, and on fr1/desk2 it rose from 8.47 to 14.03 and 16.44 mm; only fr3/nostructure_texture_near_withloop improved, and only with ground-truth velocity, so a uniform row-time rolling-shutter model does not account for the per-frame displacement either.

Table 20. Post-SLAM stages and end-to-end rate on the test set (Replica-8 / TUM-3, one GH200). Stage: mean wall time of the post-SLAM map stage per run (s). SLAM FPS: Table 1 (the stage lies outside this window for every timed system). End-to-end: frames / (SLAM window + stage). [b]The refinement runs inside the released evaluator and cannot be separated from its rendering: the stage time is an upper bound and the end-to-end rate a lower bound. [m]Colour refinement (0.09 / 0.17 times SLAM); three runs on TUM-3 (1.36 $\pm$ 0.05). No timing hook: stage from result-file modification times, within $-0.2 \pm 0.7$ s of the hooked stage on 22 runs of our 3D-Gaussian system.

| System (map) | Stage (s) | SLAM FPS | End-to-end FPS |
| --- | --- | --- | --- |
| InRaST (P) | 32 / 15 | 1.95 / 1.71 | 1.89 / 1.69 |
| InRaST + R | 361 / 176 | 1.95 / 1.71 | 1.45 / 1.50 |
| InRaST + R3D | 473 / 236 | 1.95 / 1.71 | 1.34 / 1.35 |
| InRaST-3DGS SP (P) | 133 / 95 | 1.53 / 6.04 | 1.44 / 5.08 |
| InRaST-3DGS MP (P) | 152 / 96 | 3.60 / 4.71 | 2.84 / 3.71 |
| GauS-SLAM (P) | 42 / 22 | 0.91 / 0.60 | 0.89 / 0.60 |
| 2DGS-SLAM | none | 0.67 / 1.10 | 0.67 / 1.10 |
| MonoGS (P)[m] | 220 / 155 | 0.83 / 1.55 | 0.76 / 1.36 |
| SplaTAM | none | 0.29 / 0.28 | 0.29 / 0.28 |
| LoopSplat (P)[b] | $\leq$291 / $\leq$474 | 0.69 / 0.37 | $\geq$0.61 / $\geq$0.33 |
| VarSplat (P)[b] | $\leq$326 / $\leq$486 | 0.54 / 0.33 | $\geq$0.49 / $\geq$0.29 |

**Residual definition.** A last open-loop diagnostic kept the solver and changed only the residual definition or its weights: depth only; the colour weight scaled by 0.25, 0.5 or 2; depth divided by a Kinect axial-noise model $\sigma(z)$; and a gradient-domain colour residual (Sobel luminance), alone or with intensity, on the full probe set of the objective diagnosis (497 frames, 495 of them reached in this replay). The arm selected on one half, colour weight $\times 2$ (7.060 against 7.066 mm on the five sequences), gave 7.48 against 7.22 mm for the shipped residual on the judging half, 7.84 against 7.41 mm on fr1/desk2 and 1.357 against 1.190 mm on planar_2. Depth alone raised the selection-half error to 21.1 mm and the gradient-domain residuals to 7.5–7.7 mm, so the shipped colour–depth balance is at or near the best tested, and none of the tested residuals moves the per-frame optimum towards the ground-truth-relative pose.

The test set was applied once per adopted method.

## G.1. Long real sequences

On five real development sequences, 95 % of the closed-loop difference in frame-to-frame error between InRaST and the released GauS-SLAM lies inside local maps, i.e. in frontend tracking. On identical frozen local maps (295 frames, open loop) the LM tracker is at least as accurate as the released Adam tracker (translation 7.15 against 7.66 mm, rotation equal), whereas in closed loop it is 7.24 against 6.16 mm, and each tracker is about 1 mm more accurate on the map built from its own trajectory. In closed loop the gap follows the solver: on fr2/dishes and fr3/teddy, which carry most of it, the released 120-iteration Adam loop inside our pipeline restores GauS-SLAM's accuracy (18.6 against 18.2 cm and 21.3 against 22.8 cm) at 0.45–0.58 of our frame rate, whereas GauS-SLAM's objective or backend schedule does not. A 40-iteration Adam loop at our frame rate lowered the error on the five sequences to 0.72 of ours but failed on ETH3D planar_2 (3.76 against 0.87 cm), and none of eleven further arms combining LM and Adam steps, held learning rates or observability gates passed its frame-rate or accuracy screen. Open-loop probes started at the ground-truth-relative pose place the remaining per-frame error in the full-resolution objective itself, which is displaced by at least 4.2 mm on the real sequences and by 0.017 mm on Replica; pyramid, mask and damping changes lowered the per-frame error by at most 3.5 %. Anchoring to the constant-velocity prediction, map handover and verified loop closure did not reduce the ATE either.

# H. Pre-registrations and disclosures

Table 23 lists the binding rules and outcomes of the development studies of InRaST; the selection of InRaST-3DGS, stage R and stage R3D is described in Appendices C, D and F, the tracking variants in Appendix G. The test benchmark followed claims pre-registered before any test run of an earlier configuration; Sec. 4 reports the rendering-based comparisons and Appendix K the others. *Disclosures.* (i) The tracker setting P5 was preferred over its predecessor after the fixed-map test had been read (P met the three pre-stated fixed-map criteria, P5 missed the time criterion); N3 was then selected on TUM-4 by a pre-registered rule. (ii) The core configuration of InRaST has no held-out stage. (iii) A timing-aggregation script of the tracker study parsed timing fields of earlier baseline logs on test sequences; no accuracy value was read. (iv) The test sequences were evaluated before for the baselines, an earlier configuration and InRaST-3DGS. (v) T1 switches off the released diagnostic plots, which the GauS-SLAM baseline draws inside its FPS window. (vi) A 20-frame smoke run of the frozen test snapshot returned a non-zero exit code without a traceback; its outputs were deleted unread, and all 33 benchmark runs from the same snapshot passed their checksum checks. (vii) GauS-SLAM's Replica repeats were added after the first standing had been computed; the relation rule was not changed. One repeat was re-run with the same seed after a job time limit, and one run has no post-processed map, so GauS-SLAM's room2 P-map metrics use two runs. (viii) GauS-SLAM and 2DGS-SLAM were added to the comparison after the test claims had been pre-registered. (ix) One loop-closure candidate reached the held-out set by a decision outside its rule (Appendix G). (x) The fresh set used for R3D re-uses the Replica scenes of the stage-R fresh set with new trajectories, contains fr2/rpy, which shares the scene of the test sequence fr2/xyz, and has five instead of six real sequences (Appendix F). (xi) The Cauchy anchor reached full development SLAM by a decision outside its time rule, frozen before that stage (Appendix G); it failed there, so no fresh-set or test run followed and the fresh-set trajectories stayed sealed. (xii) The tracker $\times$ map interaction and the open- versus closed-loop comparison of Sec. 5 are additional analyses; one diagnostic job hit its time limit, so part of the Replica replays of its switched-off arms is missing. The real-data part is complete. (xiii) The design of the Adam-based study was amended to isolated runs before any of its screening results was read (Appendix G). (xiv) In the coarse-level study, crashed first attempts were ruled arm failures after the runs; both arms also fail the frame-rate gate on their own terms. (xv) The two analyses of Appendix G used only existing development runs and informed the design of the later arms, which were pre-registered before their runs. (xvi) No fresh-set tracking trajectory of InRaST was unsealed by the tracking studies, and the test set was applied once per adopted method only. (xvii) In the RGB–depth timing diagnostic, a first launch of the frozen script was stopped before it wrote any output; the reported values come from the subsequent run of the same script. (xviii) In the row-band diagnostic, the band construction was amended (full-camera bands instead of strip cameras) after the pre-registered sanity check of the first construction failed in a pre-smoke and before any main run, with all tolerances unchanged; six local maps per sequence followed from the amended cost cap. The corrected error of one fr1/desk2 frame was seen during code testing; the frame was kept in the evaluation, and the outcome is the same without it. *Disclosure:* the test sequences were evaluated earlier in this project for the baselines, for an earlier configuration and for InRaST-3DGS.

On Replica, 1567 novel views at poses offset from every tenth frame and passing clearance and visibility checks on ground-truth data give the novel-view PSNR on observed pixels (N-PSNR); depth L1 uses every fifth frame; meshes are fused by TSDF integration of rendered depth and compared with the culled Replica meshes [50]. On TUM, image models differ (raw, undistorted, cropped), so we report PSNR on every fifth frame under two definitions: P1, the system's own image model over pixels with raw-image support, and P2, a common region shared by all image models. On P maps the evaluator reproduces the system-reported PSNR of InRaST and GauS-SLAM exactly (9 of 9 checks, $\Delta = 0.0000$ dB).

Table 21. Head-to-head comparison with each rendering-based baseline (test set). Each cell: InRaST / InRaST + R3D, with $+$ ours better, $\approx$ not distinguishable, $-$ ours worse; ATE is one entry because R3D keeps the poses. Rendering: N-PSNR (Replica-8) and P2 (TUM-3); depth L1 (Table 3); for a baseline with E and P maps, its better map. Speed: SLAM FPS of InRaST and end-to-end FPS of InRaST + R3D (Tables 1, 20). $^p$Plain comparison (ratio at least 1.9). $^\ell$Against the baseline's SLAM FPS. $^e$Against GauS-SLAM's P map (0.09 against 0.08 cm). $^u$P1; 2DGS-SLAM has no P2 value.

| | Replica-8 | | | | TUM-3 | | | |
|---|---|---|---|---|---|---|---|---|
| Baseline | ATE | N-PSNR | Depth L1 | Speed | ATE | P2 | Depth L1 | Speed |
| GauS-SLAM [39] | $+$ | $+/+$ | $+/-^e$ | $+/+$ | $-$ | $-/+$ | $+/\approx$ | $+/+^\ell$ |
| MonoGS [29] | $+$ | $+/+$ | $+/+$ | $+/+$ | $\approx$ | $-/+$ | $+/+$ | $+/\approx$ |
| LoopSplat [49] | $+$ | $+/+$ | $+/+$ | $+^p/+^{p,\ell}$ | $+$ | $-/+$ | $+/+$ | $+^p/+^{p,\ell}$ |
| VarSplat [40] | $+$ | $+/+$ | $+/+$ | $+^p/+^{p,\ell}$ | $+$ | $-/+$ | $+/+$ | $+^p/+^{p,\ell}$ |
| SplaTAM [21] | $+$ | $+/+$ | $+/+$ | $+^p/+^p$ | $+$ | $-/+$ | $+/+$ | $+^p/+^p$ |
| 2DGS-SLAM [47] | $+$ | $+/+$ | $+/+$ | $+/+$ | $+$ | $+^u/+^u$ | $+/+$ | $+/+$ |

Table 22. Context (test set; set means; measured by us). ATE and FPS: 3 runs per sequence; TUM P1 / P2 of InRaST: 3 runs. Rel.: relation of InRaST's ATE (pre-registered rule). TUM P1 / P2: PSNR as in Table 3 (InRaST: P map). $^d$L40 GPU (x86); FPS not comparable. $^f$TUM fr3/office: 2 frames without pose. $^g$Rendering values from the unlimited-speed setting. $^o$Map flagged by the over-fitting indicator on Replica.

| | Replica-8 | | | TUM-3 | | | | |
|---|---|---|---|---|---|---|---|---|
| System | ATE | FPS | Rel. | ATE | FPS | Rel. | P1 | P2 |
| InRaST | 0.0598 | 1.95 | – | 1.656 | 1.71 | – | 19.23 | 20.23 |
| GS-ICP SLAM [10]$^g$ | 0.186 | 12.64 | $<$ | 3.251 | 10.79 | $<$ | 17.87 | 18.17 |
| SGAD-SLAM [15]$^d$ | 0.249 | 0.51 | $<$ | 2.450 | 1.30 | $<$ | 38.62$^o$ | – |
| Photo-SLAM [17]$^f$ | 0.602 | 24.37 | $<$ | 0.996 | 20.81 | $>$ | 21.70 | 21.78 |
| CaRtGS [6]$^f$ | 0.640 | 26.34 | $<$ | 1.376 | 21.63 | $>$ | 22.29 | 22.34 |

## I. Per-run results and development runs

Table 16 lists the test runs of InRaST and Table 17 the differences and bounds behind the relations of Table 1. Under the pre-registered sensitivity analysis, which replaces InRaST's own run-to-run deviation by that of the three-run reference configuration, the bound against GauS-SLAM on Replica-8 becomes 0.0205 or 0.0349 cm (SP reference) and 0.0558 or 0.0964 cm (MP reference), and the relation becomes not distinguishable; all other relations of InRaST are unchanged except that against GauS-SLAM on TUM-3 under the most restrictive variant. Table 18 collects the development runs by tracker and back-end. Two runs of the tracker-only configuration differ by 0.002–0.017 cm per scene, and apartment_0 ranged from 0.053 to 0.098 cm over runs of the LM tracker with GauS-SLAM's back-end. T12 changes no scene beyond this range. Table 14 gives TUM-3 SSIM and LPIPS for every TUM row of Table 3.

## J. Head-to-head comparison

Table 21 restates the comparisons of Tables 1, 3 and 20 per baseline. Where both sides have three runs we apply the bound of Sec. 4.1 to each metric. With the appearance layer, the surfel system is better than or not distinguishable from every baseline in every column except two against GauS-SLAM: TUM-3 ATE and Replica-8 depth L1 (0.09 against 0.08 cm). Mesh completion is not part of the table; there SplaTAM, LoopSplat and VarSplat lead (Table 3). Same-back-end differences with their bounds (ours minus host, cm): InRaST $-0.0071/0.0057$ (Replica-8) and $+0.150/0.050$ (TUM-3); InRaST-3DGS SP $-0.396/0.099$ and $+0.012/0.088$; MP $-0.228/0.097$ and $+0.182/0.263$.

## K. Context: other tracking paradigms

Table 22 lists the pre-registered comparisons outside the rendering-based paradigm, from the same evaluation round as the baselines of Table 1. InRaST has a lower ATE than both systems that track with generalised ICP on both sets and than both feature-based systems on Replica-8, and a higher ATE than both feature-based systems on TUM-3; GS-ICP SLAM and the feature-based systems run 6–14 times faster.

Table 23. Pre-registered development studies of the surfel tracker, the throughput items and the last studies on real sequences (dev only; thresholds as frozen before the runs; candidates of the first list of Appendix G not listed again). L5: the five real development sequences; S3: fr1/desk2, fr3/structure_texture_far, ETH3D planar_2; F pair: fr2/dishes and fr3/teddy.

| Study | Data | Binding rule | Outcome |
| --- | --- | --- | --- |
| LM tracker (P5) in SLAM | Replica-HO4 | mean ATE $\leq$ 0.05335 cm; mean tracking $\leq$ 0.2348 s/frame; all runs complete, no scene $>$ 1 cm | held (0.0473 cm; 0.1445 s; max 0.0713 cm) |
| Robust scale on real data (N1–N3) | TUM-4 + 2 Replica-HO4 scenes | TUM-4 mean ATE $\leq$ 1.939 cm; tracking $\leq$ 0.465 s/frame; 2-scene Replica mean $\leq$ 0.03336 cm; all complete | held for N3 (1.932 cm; 0.350 s; 0.0283 cm) |
| Start-up candidates (N3H, N3S, N3G) | dev, frame-1 unit test + SLAM | deterministic frame-1 gate; frames 1–3 RPE $\leq$ 0.1 cm; prefix ATE $\leq 1.05\times$ | none adopted |
| Throughput (T12) | Replica-HO4 + TUM-2 | FPS ratio $\geq$ 1.40 per set; ATE ratio $\leq$ 1.05 per set; per-sequence ATE ratio $\leq$ 1.25; all complete | held (1.686 / 2.491; 0.811 / 1.018; max 1.055) |
| Open-loop diagnosis (D9) | L5 + 3 real + Replica-HO4 replays | solver gap iff the CI of LM $-$ Adam lies above 0; swaps read only if a gap exists | no gap ($-0.514$ mm, CI $[-1.056, -0.001]$); no candidate |
| Map swap / schedule (D10) | same, 38 segments | locus iff an arm closes the replayed gap beyond the replicate floor; map effect CI above 0 | no locus (T2 off worse; map effect CI $[-0.09, 1.10]$); no candidate |
| Quadratic CV damping (D11) | replay (Stage A) | A1 closure $\geq$ 0.662 mm; A2 CI $>$ 0; A3 Replica floor; A4 rotation; A5 time $\leq$ 1.05 | no arm passes (A1/A2; A4 for reduced caps) |
| Cauchy CV anchor (D12) | replay, then full dev SLAM | Stage A as D11; Stage B: L5 gmean ATE ratio $\leq$ 0.95, further real sequences $r \leq +0.05$, guards, Replica, FPS | A: one arm fails only A5 (1.081), forwarded by disclosed override (A5 $\rightarrow$ FPS $\geq$ 0.90); B fails (1.335; $+8.04$; guards) |
| Closed-loop factorial (D13) | fr2/dishes, fr3/teddy; 2–3 runs per cell | reading by the log-ATE decomposition (solver, objective, backend); objective-swap candidate: gmean ATE ratio $\leq$ 0.95 and FPS ratio $\geq$ 0.90 | gap follows the solver (pooled share 1.62); candidate fails (1.413; 0.871) |
| Adam-based and hybrid arms (D14) | L5 + S3, 4 runs; 2 Replica-HO4 scenes | F: FPS ratio $\geq$ 0.93; L5 gmean ATE ratio $\leq$ 0.90 with CI $< 1$; S3 mean $r \leq +0.05$, no gross failure; Replica within 2 SE | no arm passes (Adam-only: L5 0.717 passes, planar_2 gross failure) |
| Finish and learning-rate arms (D15, D16) | F pair; planar_2, fr1/desk2, 4 runs | F $\geq$ 0.93; mean ATE $\leq$ ours $+ \max(10\,\%, 0.1\text{ cm})$, no run $\geq 2\times$ ours $+0.5$ cm | all pass F; none passes the screen (planar_2) |
| Coarse-level arms (D17, D18) | F pair | F $\geq$ 0.93; every attempt clean (D18) | all fail F ($\leq$ 0.903) |
| Gated finish (D19) | F pair; planar_2, fr1/desk2, fr3/teddy, 4 runs | as D15, plus fr3/teddy mean $\leq 0.80\times$ ours | passes F (1.087); fails the screen (planar_2, fr1/desk2) |
| Open-loop objective diagnosis (D20) | 495 probes (L5, planar_2, fr1/desk2, Replica-HO4) | variant identified iff L5 gain $\geq 30\,\%$ with CI $> 0$, guards and time rule | none (largest gain 3.5 %) |
| RGB–depth timing (D21) | 362 probes (L5, fr1/desk2); offsets of all 8 sequences | GPU stage iff Spearman(predicted displacement, per-frame error) $\geq$ 0.30 with CI excluding 0 | no (0.08, CI $[-0.15, 0.39]$); GPU stage not run |
| Rolling-shutter correction (D22) | L5 halves (selection / judging), fr1/desk2, planar_2, Replica-HO4 | L5 error $-15\,\%$ with CI excluding 0 (ground-truth velocity); constant-velocity estimate keeps half; fr1/desk2 not worse; zero readout exact | no: 10.24 vs 7.48 mm; 11.66 mm; fr1/desk2 24.7 vs 8.4 mm; exactness passes |
| Row-band rolling-shutter rendering (D23) | as D22 | as D22 | no: 7.70 vs 6.83 mm; 8.81 mm; fr1/desk2 14.03 / 16.44 vs 8.47 mm; exactness passes |
| Residual definition (D24) | probe set of D20 (497 frames; L5 halves, fr1/desk2, planar_2, Replica-HO4) | L5 error $-15\,\%$ with CI excluding 0 on the judging half; fr1/desk2 not worse; planar_2 at most $1.10\times$ | no: colour weight $\times 2$ selected; 7.48 vs 7.22 mm; fr1/desk2 7.84 vs 7.41 mm; planar_2 $1.141\times$ |